\documentclass[11pt]{article}
\usepackage[]{acl}
\usepackage{times}
\usepackage{latexsym}
\usepackage{booktabs}
\usepackage{multirow}
\usepackage{array}
\usepackage[table]{xcolor}
\usepackage{placeins}
\usepackage{dblfloatfix}
\usepackage{graphicx}
\usepackage{tcolorbox}
\usepackage{amsmath}

\definecolor{zsblue}{RGB}{214,230,247}
\definecolor{cotgreen}{RGB}{214,240,221}
\definecolor{bnred}{RGB}{250,222,222}
\definecolor{avgtint}{RGB}{235,242,250}
\definecolor{bestgold}{RGB}{255,236,179}
 \usepackage[T1]{fontenc}
\usepackage{polyglossia}
\usepackage{fontspec}
\defaultfontfeatures[kalpurush.ttf]{Script=Bengali}
\usepackage{float}
\usepackage[verbose=silent]{microtype}

\usepackage{inconsolata}
\usepackage{graphicx}
\usepackage{todonotes}

\title{Beyond the Diagram: Probing VLMs on Bangla Geometry}

\author{
\shortstack{
Farihan Israq\textsuperscript{1*} \quad
Shatabdi Dutta Chowdhury\textsuperscript{1*} \quad
Mousumi Akter\textsuperscript{2,3 \dag} \quad
Tanzima Hashem\textsuperscript{1 \dag}
}
\\[1em]
\textsuperscript{1}Bangladesh University of Engineering and Technology (BUET)\\
\textsuperscript{2}Technical University Dortmund
\quad
\textsuperscript{3}Research Center Trustworthy Data Science and Security\\
\\
\textbf{Correspondence:} \texttt{mousumi.akter@tu-dortmund.de}
}

\begin{document}
\maketitle

\renewcommand{\thefootnote}{*}
\footnotetext{Equal Contribution}
\renewcommand{\thefootnote}{\dag}
\footnotetext{Equal Supervision}
\renewcommand{\thefootnote}{\arabic{footnote}}

\begin{abstract}
Despite growing progress in evaluating vision-language models (VLMs) on geometric reasoning, their capabilities in Bangla remain largely unexplored. Existing geometry benchmarks predominantly target high-resource languages, while Bangla mathematical reasoning benchmarks focus on text-based arithmetic and algebra, leaving geometry, particularly diagram-dependent problems, unaddressed. To bridge this gap, we introduce \textbf{BanglaGeo}, a benchmark of 9{,}693 curriculum-aligned Bangla geometry problems across five topics and multiple task settings, including \textbf{VisGeo}, a subset of 1{,}114 diagram-based problems.\footnote{The dataset will be made available upon acceptance.} We evaluate eight open-source VLMs using zero-shot and chain-of-thought (CoT) prompting in English and Bangla. On VisGeo, we compare diagrams, textual descriptions, and their combination, complemented by human-annotated error analysis across four dimensions. Our results reveal three key findings: English CoT outperforms Bangla CoT for most models, highlighting sensitivity to instruction language; textual diagram descriptions yield model-dependent gains, with limited benefits for models already proficient in visual interpretation; and no model dominates across all tasks, although Gemma-3 performs well on text-based tasks and achieves the highest overall human evaluation score.
\end{abstract}

\section{Introduction}
Geometry problem solving is inherently multimodal: textual statements provide context, while diagrams often encode critical information, such as lengths, angles, and spatial relationships. Vision-language models (VLMs) jointly process visual and textual inputs~\cite{openai2023gpt4v}, using visual grounding~\cite{peng2023kosmos2} to connect diagram elements with problem statements.

Despite this potential, VLMs often overlook diagrams and struggle with complex geometric reasoning~\cite{zhang2024mathverse, fu2026geolaux}. Recent studies identify diagram interpretation as a major source of errors~\cite{xu2026mathflow}, motivating evaluations of intermediate reasoning steps alongside final-answer accuracy~\cite{yan2026errorradar, sun2024mmmath}. However, existing benchmarks predominantly cover English and Chinese~\cite{lu2021intergps, chen2021geoqa, lu2024mathvista, zhang2024geoeval}, leaving VLMs’ geometric reasoning in other languages underexplored.

Bangla is one of the world’s most widely spoken languages but remains under-resourced in NLP. Existing Bangla mathematical reasoning benchmarks focus mainly on text-based arithmetic and algebra, while geometry is rarely addressed—especially problems that rely on diagrams~\cite{prama-etal-2025-banglamath, e-sobhani-etal-2026-mathmist}. Consequently, VLMs’ ability to solve Bangla geometry problems remains unknown.

To address this gap, we introduce \textbf{BanglaGeo}, a curriculum-aligned benchmark for Bangla geometry problem solving. To the best of our knowledge, it is the first benchmark of its kind, covering both text-based and selected diagram-based problems. Our results show that VLMs generally understand Bangla problem statements but remain sensitive to Bangla instructions and struggle with multi-step reasoning. Textual diagram descriptions can compensate for weak visual perception but offer limited additional benefits to models that already interpret diagrams effectively. Although no model excels at every task, Gemma-3 performs best on text-based problems under CoT and earns the highest overall score in human evaluation.
Our main contributions are:

\begin{itemize}
\item We introduce \textbf{BanglaGeo}, a benchmark comprising 9{,}693 Bangla geometry problems across five curriculum-aligned domains and multiple task settings, including \textbf{VisGeo}, a dedicated subset for evaluating diagram-based geometric reasoning.

\item We systematically evaluate eight open-source VLMs using zero-shot and chain-of-thought (CoT) prompting in English and Bangla, establishing baseline performance for Bangla geometry problem solving.

\item We investigate the effect of visual information representation by comparing diagrams, textual diagram descriptions, and their combination on VisGeo.

\item We complement answer-level evaluation with human assessment across four dimensions: diagram interpretation, geometric knowledge, mathematical reasoning, and Bangla comprehension, enabling a fine-grained analysis of model errors.
\end{itemize}

\section{Related Work}

\paragraph{Geometry Problem Solving in NLP}
\label{sec:gps-nlp}
Geometry problem solving (GPS) is a longstanding benchmark for multimodal reasoning in NLP~\cite{seo2015solving, chen2021geoqa}. Early symbolic systems, including GEOS~\cite{seo2015solving}, Inter-GPS~\cite{lu2021intergps}, and GeoQA~\cite{chen2021geoqa}, combined diagram parsing, formal-language processing, and theorem search but generalized poorly beyond predefined rules~\cite{cho2026survey, sobhani2026multiagent}. Recent VLM-based benchmarks, such as Geometry3K~\cite{lu2021intergps} and MathVerse~\cite{zhang2024mathverse}, evaluate general models but reveal that strong answer accuracy does not necessarily reflect genuine diagram understanding. To diagnose such limitations, GeoLaux~\cite{fu2026geolaux} categorizes errors in solution processes, FlowVerse and MathFlow~\cite{xu2026mathflow} disentangle perception from reasoning, and \cite{sobhani2026multiagent} investigate modular perception–solver pipelines. However, these benchmarks and methods focus mainly on English and Chinese. Beyond geometry, MATH-IDN~\cite{xiao-etal-2026-math}
highlights disparities in mathematical reasoning across Indonesian and three local languages.

\begin{figure*}[htb]
    \centering
    \includegraphics[width=0.98\textwidth]{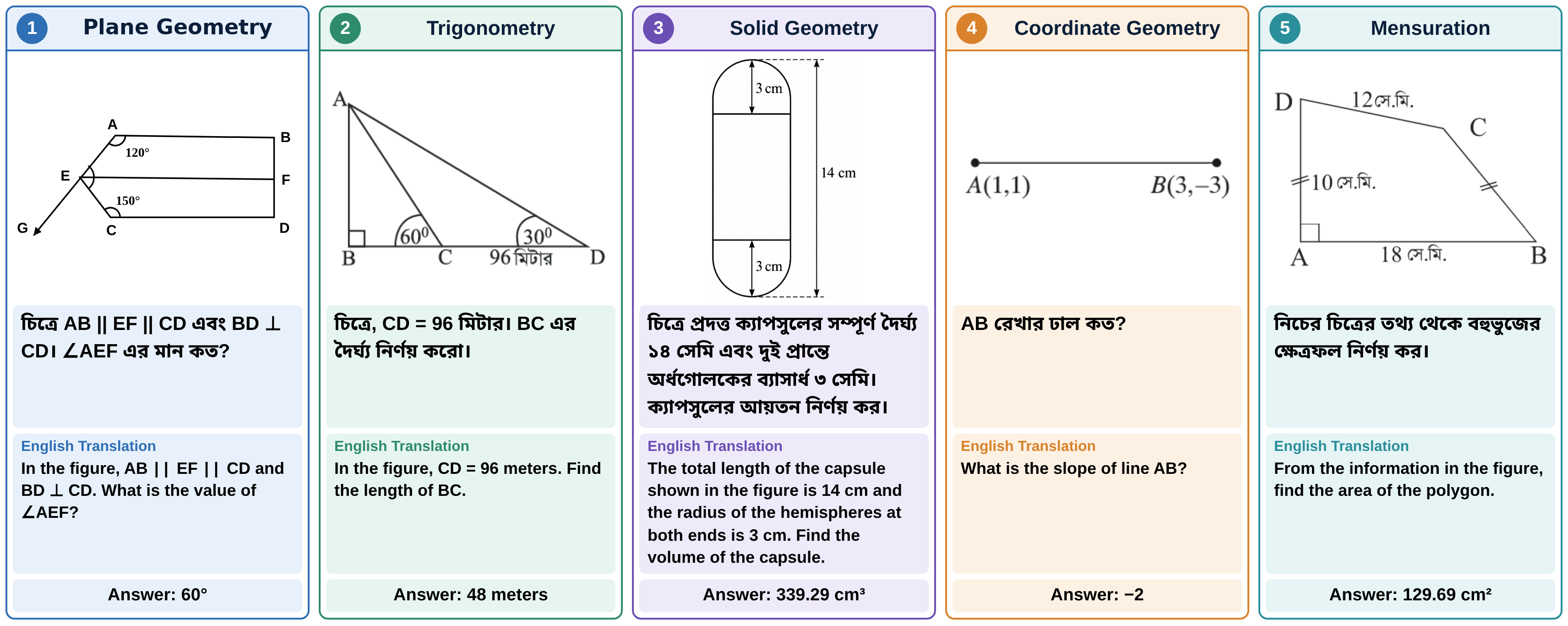}
    \caption{Representative VisGeo problems from BanglaGeo, covering each geometry topic. Each example includes the diagram, the original Bangla question, its English translation, and the corresponding answer.}
    \label{fig:system_diagram_1}
\end{figure*}

\paragraph{Mathematical Reasoning in Bangla}
Recent work introduced benchmarks for mathematical reasoning in Bangla. BanglaMATH~\cite{prama-etal-2025-banglamath} provides 1.7k grade-labeled word problems and highlights language-related performance gaps, while BenNumEval~\cite{ahmed-etal-2025-bennumeval} covers 3.2k problems for six numerical reasoning tasks. MathMist~\cite{e-sobhani-etal-2026-mathmist} evaluates 13 languages, including 2,890 Bangla--English problem pairs, and finds reduced reasoning consistency in low-resource languages. Other resources target aspects of mathematical word problems, including operation prediction~\cite{DBLP:journals/dai/MondalKMPS25}, Bangla arithmetic~\cite{DBLP:journals/corr/abs-2501-02599}, and step-by-step solution generation in SOMADHAN~\cite{DBLP:journals/corr/abs-2505-21354}. However, these resources address arithmetic and algebra. More recently, ChitraMiti~\cite{reza2026chitramiti} probes visual grounding and modality reliance in VLMs using 12.8k synthetic planar geometry problems translated from English into Bangla along with 500 diagrams from NCTB book, leaving broader curriculum-aligned coverage of diverse geometry tasks unaddressed.

\paragraph{Research Gap and Our Contribution}

To the best of our knowledge, systematic evaluation of VLMs on Bangla geometry remains limited, particularly across diverse geometry domains and task formats grounded in curriculum-based problems from national textbooks. We address this gap with \textbf{BanglaGeo}, the first large-scale benchmark for Bangla geometry, covering both text-based numerical problems and diagram-grounded tasks.

\section{BanglaGeo Dataset}
 We introduce \textbf{BanglaGeo}, a benchmark for evaluating modern VLMs' multi-step geometric reasoning and diagram interpretation in Bangla. It comprises 9,693 geometry problems in two disjoint subsets: 8,579 text-only numerical problems and 1,114 diagram-grounded problems, collectively called \textbf{VisGeo}. Aligned with Bangladesh's National Curriculum and Textbook Board (NCTB) standards, BanglaGeo covers three educational levels: Junior Secondary (Classes 7–8), Secondary (Classes 9–10), and Higher Secondary (Classes 11–12). It spans five areas: \textit{plane geometry} (lines, angles, triangles, polygons, circles, congruence, and similarity); \textit{trigonometry} (ratios, identities, heights, and distances); \textit{coordinate geometry} (points, lines, slopes, and distance); \textit{solid geometry} (three-dimensional shapes and their properties); and \textit{mensuration} (perimeter, area, and volume). Table~\ref{tab:sample_problems} presents representative text-only problems, and Figure~\ref{fig:system_diagram_1} shows diagram-grounded VisGeo examples. BanglaGeo will be publicly released under the Creative Commons Attribution--ShareAlike 4.0 International (CC~BY--SA~4.0) license.

\begingroup
\newcommand{\bgtranslation}[1]{%
  \par\vspace{1pt}{\footnotesize\itshape\color{black!65}[#1]\par}}
\newcommand{\bganswer}[1]{%
  \par\vspace{1pt}{\footnotesize\textbf{Answer:} #1\par}}
\newcommand{\bgtask}[1]{%
  \rowcolor{blue!8}\textbf{\textsf{#1}}\\\hline}
\begin{table}[t]
\centering
\footnotesize
\setlength{\tabcolsep}{5pt}
\setlength{\arrayrulewidth}{0.4pt}
\setlength{\extrarowheight}{1pt}
\arrayrulecolor{black!50}
\renewcommand{\arraystretch}{1.0}
\begin{tabular}{|>{\raggedright\arraybackslash}p{\dimexpr\columnwidth-2\tabcolsep-2\arrayrulewidth\relax}|}
\hline
\bgtask{Multiple Choice Question (MCQ)}
{\fontspec{kalpurush.ttf}একটি ঘুড়ির পরিসীমা $24$ সে.মি. এবং অসমান বাহুদ্বয়ের অনুপাত $2:1$ হলে এর ক্ষুদ্রতর বাহুর দৈর্ঘ্য কত সে.মি.?}\par
\vspace{1pt}
{\fontspec{kalpurush.ttf}ক)~$8$ \quad খ)~$6$ \quad গ)~$4$ \quad ঘ)~$3$}
\bgtranslation{The perimeter of a kite is 24~cm and the ratio of its unequal sides is $2:1$. What is the length of its shorter side, in cm?\newline
A)~8 \quad B)~6 \quad C)~4 \quad D)~3}
\bganswer{{\fontspec{kalpurush.ttf}গ)} (C) $4$~cm}
\\[2pt]
\hline
\bgtask{Statement Verification (SV)}
{\fontspec{kalpurush.ttf}$3x-2y-4=0$ রেখা $x$ এবং $y$ অক্ষকে যথাক্রমে $A$ ও $B$ বিন্দুতে ছেদ করে। $B$ বিন্দুর স্থানাঙ্ক হলো $(0,-2)$।}
\bgtranslation{The line $3x-2y-4=0$ meets the $x$- and $y$-axes at $A$ and $B$, respectively. The coordinates of $B$ are $(0,-2)$.}
\bganswer{\textbf{True}}
\\[2pt]
\hline
\bgtask{Geometry Word Problem (GeoWP)}
{\fontspec{kalpurush.ttf}একটি প্রিজমের ভূমি $4$ সে.মি. বাহুবিশিষ্ট সমবাহু ত্রিভুজ এবং উচ্চতা $5$ সে.মি. হলে, এর আয়তন নির্ণয় কর।}
\bgtranslation{The base of a prism is an equilateral triangle of side 4~cm, and its height is 5~cm. Find its volume.}
\bganswer{$34.64\,\mathrm{cm}^{3}$}
\\[2pt]
\hline
\end{tabular}
\caption{Representative text-only problems from BanglaGeo (English translations in brackets).}
\label{tab:sample_problems}
\end{table}
\endgroup

\subsection{Data Collection}

\textbf{BanglaGeo} was curated from academic textbooks and supplementary learning materials used in Bangladesh’s education system. Sources included PDF versions of junior secondary and secondary textbooks obtained from the National Curriculum and Textbook Board (NCTB) website\footnote{\url{https://nctb.gov.bd}} and hardcopies of NCTB-approved mathematics textbooks for the higher secondary level. We also included examination question banks and curriculum-aligned guidebooks published by Panjeree Publications\footnote{\url{https://www.panjeree.com}}. Only problems relevant to the benchmark's five target topics were retained.

\paragraph{Problem Extraction} Problems were extracted from digital textbooks through PDF screenshots and from printed materials through high-resolution page photographs, forming the raw image corpus. Three commercial multimodal LLMs—GPT-5.6 Sol, Gemini 3.6 Flash, and Claude Sonnet 5—were used to transcribe Bangla text and mathematical notation. The authors independently verified all transcriptions against the source images and resolved discrepancies through discussion.

Diagrams were manually cropped after automated LLM-based cropping produced unreliable results. For a randomly selected subset of diagram-based problems, GPT-5.6 Sol and Claude Sonnet 5 generated textual diagram descriptions to support evaluation with the diagram alone, its textual perception alone, or both together.

\paragraph{Augmentation Strategy}\label{subsec:augmentation} Textbook exercises often follow a single-question format, limiting the diversity of benchmark evaluations. To address this limitation, we perform bidirectional format augmentation on textbook-derived problems (see Table~\ref{tab:bidirectional_conversion}  Appendix~\ref{app:binary_data_augmentation_example} for details). We convert MCQs into open-ended problems by removing answer choices and retaining the correct option as the reference answer, excluding questions that require the choices, contain multiple correct options, or lose mathematical consistency or intent upon conversion.
Conversely, we convert open-ended problems into MCQs by generating plausible distractors rather than random options, which may inflate accuracy. Following prior work on LLM-based distractor generation~\cite{feng2024exploring, alhazmi2024distractor}, we use one-shot prompting with Claude Opus 5.5, conditioned on each problem and its verified reference answer. We further convert MCQs, open-ended problems, and textbook theorems into true/false SV statements.

\paragraph{Human Verification} To mitigate transcription and augmentation errors, the authors independently re-solved each problem and verified its answer against the source. Errors were corrected through direct editing or manual review, and corrections were propagated across corresponding MCQ, word-problem, and entailment variants to ensure consistency. Problems lacking concise, verifiable answers were excluded.

\subsection{Dataset Statistics}
\label{subsec:stats}

\begin{figure}[t]
  \centering
  \includegraphics[width=0.9\columnwidth]{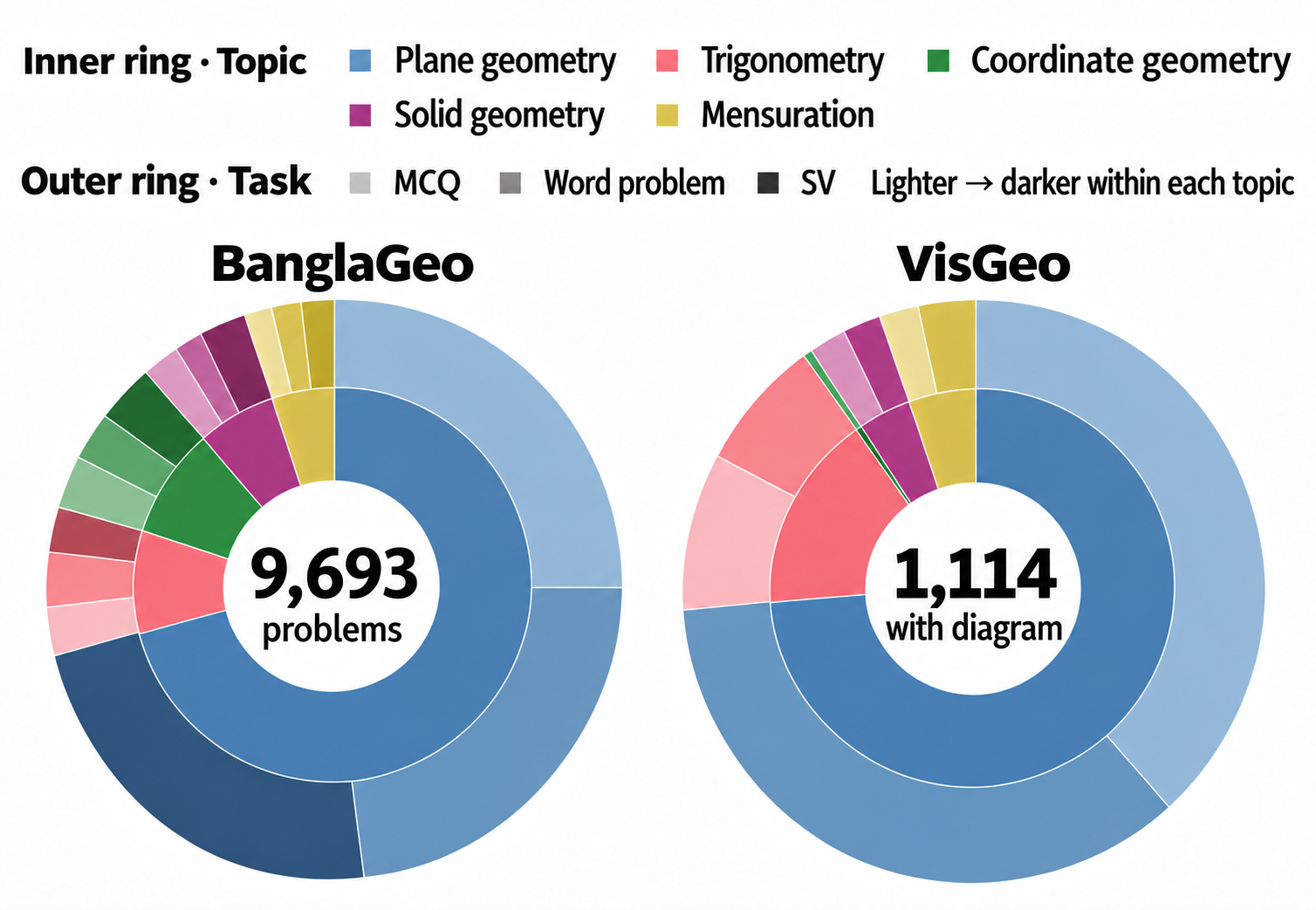}
  \caption{Topic and task-format composition of BanglaGeo. The inner ring is
  the geometry topic; the outer ring splits each topic into the three task
  formats.}
  \label{fig:donuts}
\end{figure}

Table~\ref{tab:stats} along with Figures~\ref{fig:donuts} summarize BanglaGeo's distributions across geometry domains, task formats, curriculum levels, and data sources. The dataset contains 3,328 MCQs, 3,118 word problems (GeoWP), and 3,247 statement-verification items (SV), enabling evaluation across three complementary reasoning formats. The diagram-grounded subset, \textbf{VisGeo}, comprises 1,114 problems (11.5\% of the corpus), including 582 MCQs and 532 GeoWP items; plane geometry and trigonometry account for 91.1\% of this subset. Of the full corpus, 3,596 problems originate from textbooks and guidebooks, while 6,097 result from data augmentation. Most problems target secondary (49.8\%) and higher secondary (46.9\%) levels, with 3.3\% drawn from Classes 7-8 (More details are in Appendix~\ref{app:stats}).

\begin{table}[t]
\centering

\resizebox{\columnwidth}{!}{%
\begin{tabular}{lrrrrrr}
\hline
\textbf{Topic} & \textbf{MCQ} & \textbf{WP} & \textbf{SV} & \textbf{All} &
\textbf{\%} & \textbf{Diag.} \\
\hline
Plane geometry & 2,430 & 2,219 & 2,266 & 6,915 & 71.3 & 828 \\
Trigonometry & 299 & 307 & 258 & 864 & 8.9 & 187 \\
Coordinate geom. & 282 & 272 & 315 & 869 & 9.0 & 4 \\
Solid geometry & 176 & 163 & 280 & 619 & 6.4 & 40 \\
Mensuration & 141 & 157 & 128 & 426 & 4.4 & 55 \\
\hline
\textbf{Total} & \textbf{3,328} & \textbf{3,118} & \textbf{3,247} &
\textbf{9,693} & \textbf{100.0} & \textbf{1,114} \\
\hline
\end{tabular}%
}
\caption{Topic-wise distribution across the five geometry topics. WP: word
problems; SV: statement verification; Diag.: problems accompanied by a diagram
(the VisGeo subset, counted within the MCQ and GeoWP columns, not added to
\textbf{All}).}
\label{tab:stats}
\end{table}

\begin{figure*}[t]
  \centering
  \includegraphics[width=0.95\textwidth]{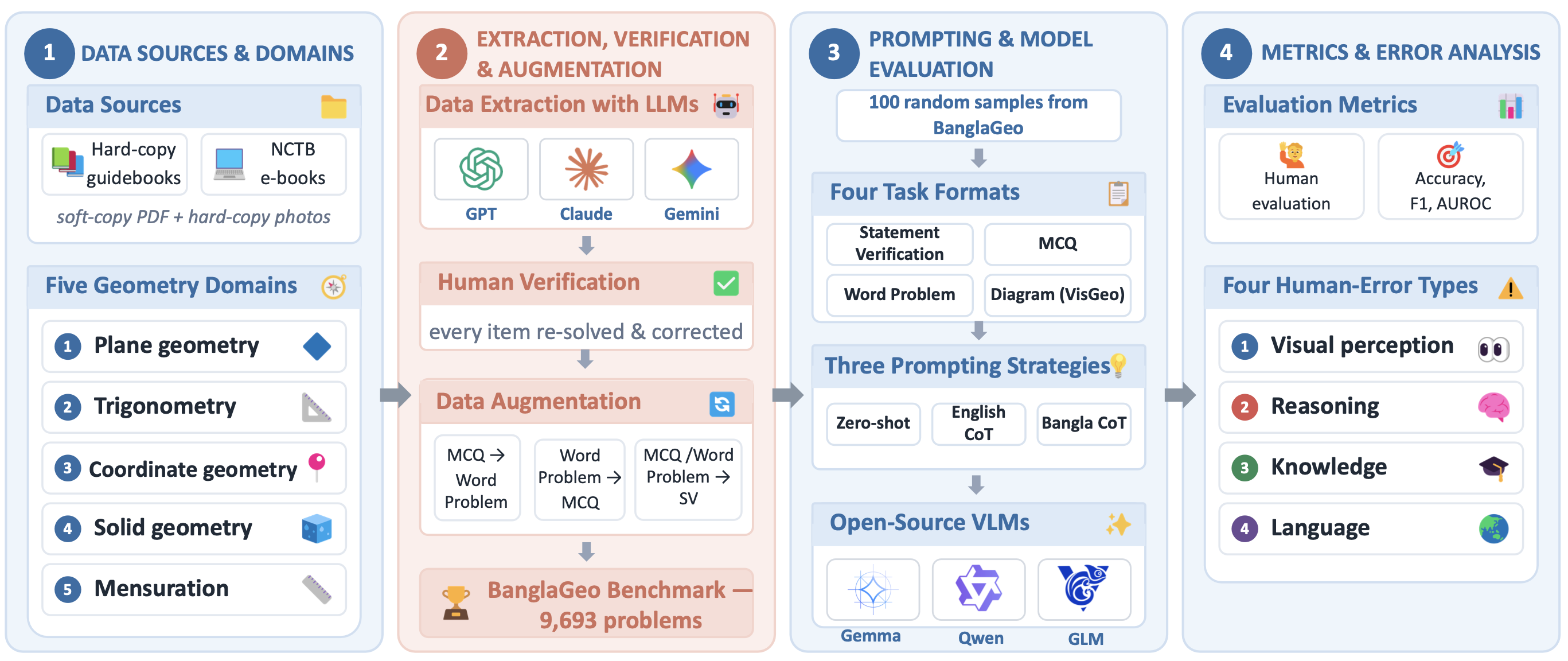}
  \caption{Overview of the \textsc{BanglaGeo} pipeline: data collection,
  dataset construction, evaluation across four tasks and three prompting
  strategies with eight open-weight VLMs, and metric and error analysis.}
  \label{fig:pipeline}
\end{figure*}

\section{Experimental Design}

This section outlines BanglaGeo’s tasks, model configurations, prompting strategies, and evaluation metrics. Figure~\ref{fig:pipeline} illustrates the complete data curation and evaluation pipeline.

\subsection{Overview of the BanglaGeo Tasks}
BanglaGeo comprises four geometry problem-solving tasks. 

\textbf{Geometry Word Problem (GeoWP)} evaluates open-ended reasoning by requiring models to generate answers without candidate options. \textbf{Multiple-Choice Questions (MCQ)} assesses answer selection among plausible distractors, while \textbf{Statement Verification (SV)} evaluates the classification of geometric claims as \emph{True} or \emph{False}. \textbf{Visual Geometry (VisGeo)} assesses diagram-grounded reasoning. For a randomly selected subset, we generate textual perceptions describing diagram elements and spatial relations, enabling evaluation under three input settings: \textit{Vision-Grounded (V+Q)}, which provides the diagram and question; \textit{Perception-Grounded (P+Q)}, which provides only the textual perception and question; and \textit{Perception-Augmented (V+P+Q)}, which provides the diagram, its textual perception, and the question.

\subsection{Models}
\label{subsec:models}

We evaluate eight open-source vision language models (VLMs) ranging from 8B to  32B parameters: Gemma-3-12B~\cite{gemma3}, GLM-4.1V-9B-Thinking~\cite{glm4v}, Qwen2.5-VL-32B~\cite{qwen25vl}, InternVL3-8B~\cite{internvl3}, Llama-3.2-11B-Vision~\cite{llama32}, MiniCPM-V-4.5~\mbox{\cite{minicpmv}}, Phi-4-Reasoning-Vision-15B~\cite{phi4}, and Pixtral-12B~\cite{pixtral}. We evaluate each model on the four BanglaGeo tasks (SV, MCQ, GeoWP, and VisGeo) under the three prompting strategies (Details in \S\ref{subsec:prompting}). We emphasize open-source models to ensure scientific reproducibility. We use greedy decoding (T=0, sampling disabled) for deterministic inference and 4-bit quantization to fit models up to 32B parameters on a single 24 GB NVIDIA RTX 4090 GPU. The generation budget ranges from 64 tokens (zero-shot) to 512--3{,}072 tokens (chain-of-thought and reasoning models).

\subsection{Prompting Strategies}
\label{subsec:prompting}

Because VLMs are sensitive to prompt format~\cite{zhao2021calibrate}, we evaluate three prompting strategies on the text-based tasks (SV, MCQ, and GeoWP). All prompts frame the model as a bilingual geometry expert, provide the problem in Bangla, and require an English response ending with \texttt{Answer: [answer]} for consistent answer extraction. \textbf{Zero-Shot (ZS)}: Requests only the final answer, measuring direct geometry-solving ability without explicit reasoning. \textbf{English CoT (CoT-EN)}~\cite{wei2022chain}: Uses English instructions and ``Let's think step by step'' to elicit step-by-step reasoning, following~\cite{shi2023language}. \textbf{Bangla CoT (CoT-BN)}: Uses the same CoT strategy with Bangla instructions to assess the effect of reasoning in the problem's language. For VisGeo, we retain these prompts and vary only the visual input.

\subsection{Evaluation Metrics}
\label{sec:eval}
For GeoWP, where reference answers take heterogeneous forms, we extract predictions and compare them with ground truth using a multi-step, regex-based pipeline. The pipeline treats equivalent surface forms as identical, including ratios (e.g., \texttt{2:3} and \texttt{2/3}), roots expressed in \LaTeX{} or decimal form, equations, coordinate points, and symbolic or numeric $\pi$-expressions. We report exact-match accuracy after normalization~\cite{hendrycks2021math}. For MCQ, we report accuracy. For SV, a binary classification task, we report accuracy, macro-averaged F1, and AUROC to account for the slight imbalance between true and false statements. For VisGeo, we use the same normalized exact-match accuracy as GeoWP across all three input settings: V+Q, P+Q, and V+P+Q.

\section{Results}

\label{sec:results}
\begin{figure}[t]
  \centering
  \includegraphics[trim= 0 0 0 35 cm, clip, width=0.9\columnwidth]{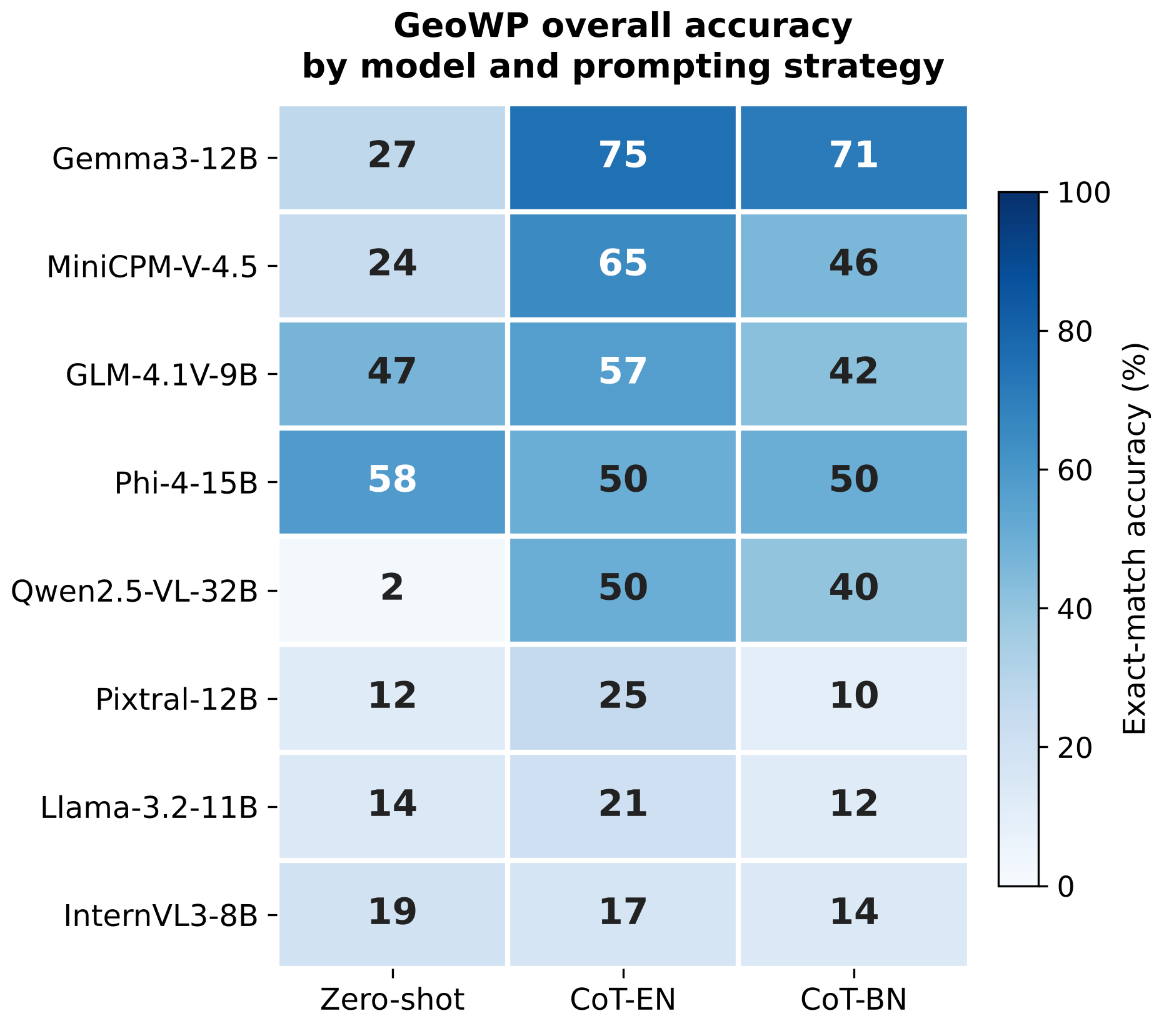}
  \caption{GeoWP exact-match accuracy (\%), averaged over the five geometry
  topics, for each model under the three prompting strategies.}
  \label{fig:geowp_heatmap}
\end{figure}

\subsection{Quantitative Evaluation}
\paragraph{RQ1: Does explicit chain-of-thought improve Bangla geometry solving across answer formats and model types?}

Explicit chain-of-thought (CoT) improves geometry-solving performance on average, with gains concentrated in open-answer tasks and models without a built-in reasoning trace. CoT-EN attains the highest accuracy on all four tasks. Figure~\ref{fig:geowp_heatmap} shows that the clearest gains appear on GeoWP, where a model must compute an answer rather than select one. Under CoT-EN, Gemma-3 and Qwen2.5-VL each \textit{rise by $48$ percentage points}. CoT-BN also improves several models over zero-shot on GeoWP (e.g., MiniCPM-V from $24\%$ to $46\%$), suggesting that writing out intermediate steps thus helps most on problems requiring successive calculations. However, native reasoning attenuates the benefit of CoT. Phi-4-RV leads most zero-shot tasks, yet its \textit{GeoWP accuracy falls from $58\%$ to $50\%$ under CoT-EN}.

Table~\ref{tab:visgeo_results} shows that CoT-EN also produces the strongest VisGeo results, peaking at $52.6\%$ (Gemma-3, Perception-Grounded), yet accuracy only narrowly exceeds $50\%$ even under the best prompt, underscoring the difficulty of diagram-grounded reasoning. The scope for further improvement is more limited in closed-answer formats. GLM-4.1V-Thinking barely shifts on closed formats: MCQ $85\%\!\to\!84\%$ and SV $91\%\!\to\!93\%$ (Table~\ref{tab:mcq_results} and Table~\ref{tab:entailment_results}). CoT also carries a completion risk; long outputs occasionally end before the required \texttt{Answer:} field.

\begin{tcolorbox}[colback=avgtint, colframe=black!30, boxrule=0.5pt,
  left=6pt, right=6pt, top=4pt, bottom=4pt]
\small\textbf{Finding:} 
 CoT improves Bangla geometry solving most for open-answer tasks and models without native reasoning, while closed-answer tasks and reasoning models show marginal effects with CoT.
\end{tcolorbox}

\paragraph{RQ2: Does instruction language affect accuracy when the Bangla problem remains unchanged?}

English instructions generally outperform Bangla instructions across all four tasks. Since CoT-EN and CoT-BN share the same reasoning scaffold and Bangla problem, this gap isolates the effect of instruction language, with Bangla instructions reducing accuracy for several models. Compared with CoT-EN, CoT-BN reduces GeoWP accuracy by 19\% for MiniCPM-V and 15\% for GLM-4.1V-Thinking (Figure~\ref{fig:geowp_heatmap}). For Qwen2.5-VL, CoT-BN lowers accuracy by 39\% on MCQs and 17\% on SV problems compared with CoT-EN (Tables~\ref{tab:mcq_results} and~\ref{tab:entailment_results}). Qwen2.5-VL's SV AUROC and macro-F1 also decline by 7\% and 9\%, respectively. However, language sensitivity varies by model and task: Gemma-3 declines by only 4\% on both GeoWP and SV, while GLM-4.1V-Thinking and Llama-3.2-Vision maintain their MCQ accuracy.

\begin{tcolorbox}[colback=avgtint, colframe=black!30, boxrule=0.5pt,
  left=6pt, right=6pt, top=4pt, bottom=4pt]
\small\textbf{Finding:} Instruction language shapes accuracy - holding the Bangla
problem fixed, English instructions generally outperform Bangla ones, though the
effect is model-dependent rather than universal.
\end{tcolorbox}

\begin{table*}[!t]
\centering
\definecolor{bestblue}{RGB}{214,230,247}%
\def\best#1{\cellcolor{bestblue}\textbf{#1}}%
\setlength{\tabcolsep}{5pt}%
\renewcommand{\arraystretch}{1.15}%
\resizebox{0.95\textwidth}{!}{%
\begin{tabular}{@{}l cccccccc}
\toprule
\textbf{Prompt} & \shortstack{\textbf{Gemma-3}\\\textbf{12B}} & \shortstack{\textbf{GLM-4.1V}\\\textbf{9B}} & \shortstack{\textbf{InternVL3}\\\textbf{8B}} & \shortstack{\textbf{Llama-3.2-V}\\\textbf{11B}} & \shortstack{\textbf{MiniCPM-V-4.5}\\\textbf{8B}} & \shortstack{\textbf{Phi-4-RV}\\\textbf{15B}} & \shortstack{\textbf{Pixtral}\\\textbf{12B}} & \shortstack{\textbf{Qwen2.5-VL}\\\textbf{32B}} \\
\midrule
\multicolumn{9}{@{}l}{\textbf{Diagram-Grounded (V+Q)}} \\
\midrule
Zero-shot   & 19.0 & \best{41.6} & 7.4 & 7.6 & 28.8 & 14.0 & 19.8 & 1.8 \\
CoT-EN & 44.2 & 34.8 & 8.0 & 26.6 & 40.2 & 28.4 & 2.8 & \best{52.2} \\
CoT-BN  & \best{41.2} & 30.2 & 9.2 & 2.8 & 31.6 & 30.0 & 2.0 & 22.6 \\
\midrule
\multicolumn{9}{@{}l}{\textbf{Perception-Grounded (P+Q)}} \\
\midrule
Zero-shot   & 30.6 & 39.6 & 16.6 & 16.0 & 28.2 & \best{49.6} & 23.6 & 0.8 \\
CoT-EN & \best{52.6} & 31.2 & 11.0 & 5.0 & 44.8 & 35.8 & 26.6 & 44.6 \\
CoT-BN  & \best{46.0} & 28.2 & 13.6 & 3.8 & 36.8 & 37.6 & 13.6 & 36.4 \\
\midrule
\multicolumn{9}{@{}l}{\textbf{Perception-Augmented (V+P+Q)}} \\
\midrule
Zero-shot   & 27.4 & \best{40.0} & 19.4 & 7.4 & 31.8 & 29.6 & 22.4 & 4.4 \\
CoT-EN & 48.6 & 34.6 & 11.0 & 26.4 & 46.6 & 43.8 & 20.4 & \best{49.2} \\
CoT-BN  & \best{45.4} & 27.4 & 10.0 & 0.0 & 29.4 & 42.2 & 15.0 & 24.4 \\
\bottomrule
\end{tabular}%
}
{\setlength{\fboxsep}{1pt}%
\caption{VisGeo accuracy (\%) under the three input settings and three prompting strategies, averaged over the five geometry topics. The best score in each row is \colorbox{bestblue}{\textbf{highlighted}}.}%
\label{tab:visgeo_results}}
\end{table*}

\paragraph{RQ3: Do models struggle more with recognizing diagram features or geometric reasoning?}

\begin{figure}[t]
  \centering
  \includegraphics[width=0.9\columnwidth]{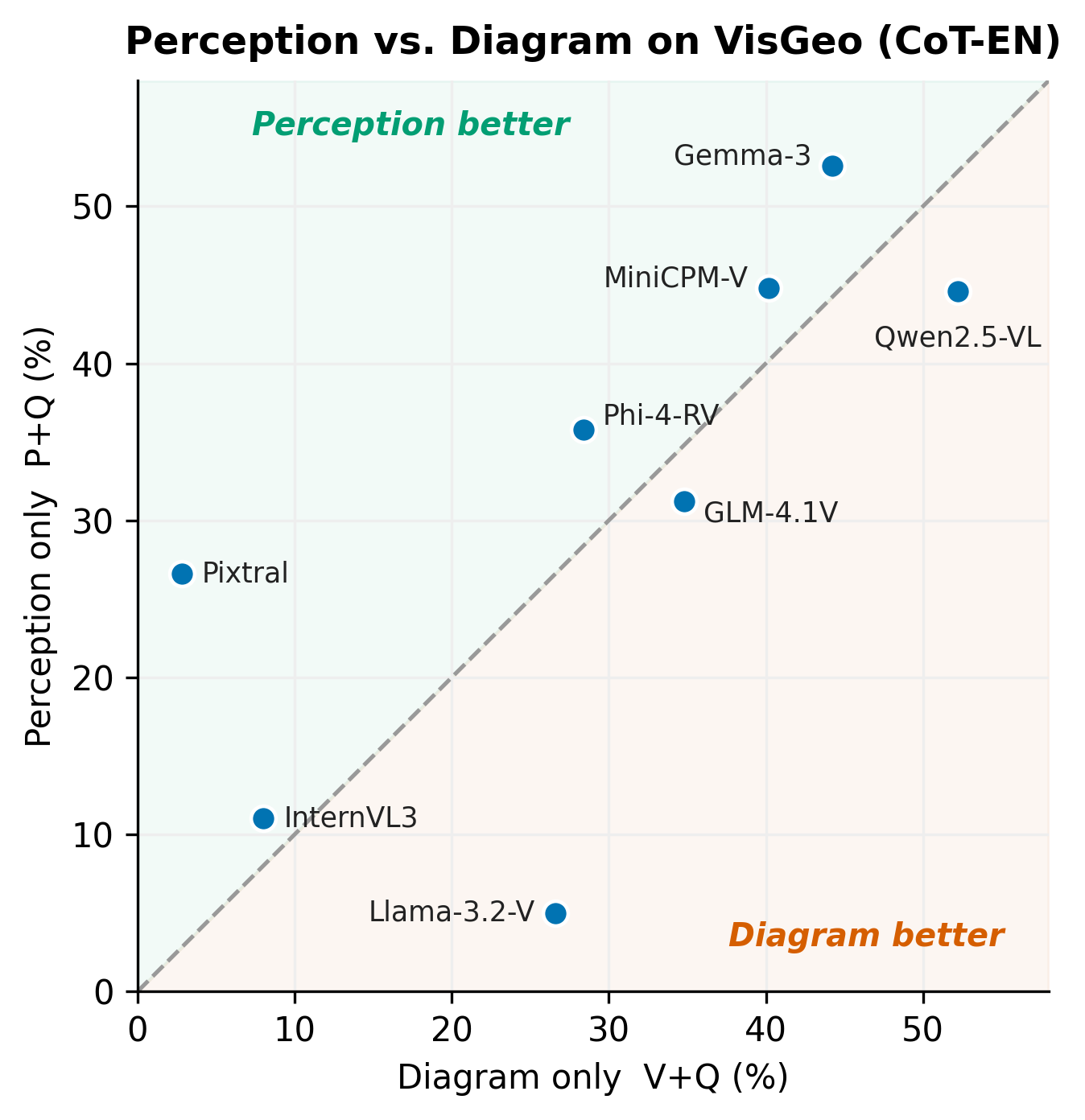}
  \caption{VisGeo perception vs. diagram performance under CoT-EN; points above the diagonal favor perception.}
  \label{fig:visgeo_perc_vs_diag}
\end{figure}

VisGeo errors arise from misperceiving diagrams or reasoning incorrectly over them, with dominant failure modes varying by model capability. Lower-performing models struggle with visual perception, while stronger models more often fail at reasoning. We compare vision-grounded (V+Q), perception-grounded (P+Q), and perception-augmented (V+P+Q) inputs in Table~\ref{tab:visgeo_results}\footnote{Llama-3.2-Vision's 0.0 (V+P+Q, CoT-BN) is a generation failure: outputs degenerate into repetitive Bangla text and never reach an \texttt{Answer} line, consistently across ten re-runs of five samples.} and Figure~\ref{fig:visgeo_perc_vs_diag}.

Under CoT-EN, replacing the diagram with a textual description improves accuracy by about $24$ points for Pixtral ($2.8\%\!\to\!26.6\%$) but only $3$ points for InternVL3 ($8.0\%\!\to\!11.0\%$), suggesting that visual information extraction is more challenging than reasoning over textual representations~\cite{xu2026mathflow}.
In contrast, Qwen2.5-VL and GLM-4.1V perform better with diagrams. Providing both inputs together offers no meaningful gain over the better single-input setting for these models. Overall, diagram-grounded problems remain harder than text-only problems for all models.

\begin{tcolorbox}[colback=avgtint, colframe=black!30, boxrule=0.5pt,
  left=6pt, right=6pt, top=4pt, bottom=4pt]
\small\textbf{Finding:} Perceiving the diagram is a key constraint for some models, whereas reasoning over visual information remains a challenge even for more capable models.
\end{tcolorbox}

\paragraph{RQ4: Do constrained-answer formats (MCQ, True/False) reliably measure geometric ability or favor answer-space shortcuts?}

\begin{table*}[!t]
\centering
\definecolor{bestblue}{RGB}{214,230,247}%
\definecolor{samegreen}{RGB}{214,240,221}%
\def\best#1{\cellcolor{bestblue}\textbf{#1}}%
\def\same#1{\cellcolor{samegreen}#1}%
\small
\setlength{\tabcolsep}{9pt}%
\renewcommand{\arraystretch}{1.15}%
\begin{tabular}{@{}l cc cc cc}
\toprule
\multirow{2}{*}{\textbf{Model}} & \multicolumn{2}{c}{\textbf{Zero-shot}} & \multicolumn{2}{c}{\textbf{CoT-EN}} & \multicolumn{2}{c}{\textbf{CoT-BN}} \\
\cmidrule(lr){2-3} \cmidrule(lr){4-5} \cmidrule(l){6-7}
 & Original & Random & Original & Random & Original & Random \\
\midrule
Gemma-3-12B                & 0.49 & 0.51 & \best{0.95} & 0.94 & \best{0.92} & 0.91 \\
GLM-4.1V-9B-Thinking       & 0.85 & 0.86 & \same{0.84} & \same{0.84} & \same{0.84} & \same{0.84} \\
InternVL3-8B               & 0.43 & 0.39 & 0.56 & 0.52 & 0.45 & 0.43 \\
Llama-3.2-11B-Vision       & 0.36 & 0.29 & 0.37 & 0.29 & 0.37 & 0.34 \\
MiniCPM-V-4.5              & 0.55 & 0.51 & 0.94 & 0.89 & 0.86 & 0.87 \\
Phi-4-Reasoning-Vision-15B & \best{0.93} & 0.90 & \same{0.92} & \same{0.92} & 0.81 & 0.84 \\
Pixtral-12B                & \same{0.27} & \same{0.27} & 0.50 & 0.48 & 0.43 & 0.42 \\
Qwen2.5-VL-32B             & 0.58 & 0.63 & 0.92 & 0.93 & 0.53 & 0.54 \\
\bottomrule
\end{tabular}
{\setlength{\fboxsep}{1pt}%
\caption{MCQ accuracy under three prompting strategies with the
original option order (Orig.) and with the options of the same items
shuffled (Rand.). The best original-order score in each column is
\colorbox{bestblue}{\textbf{highlighted}}; \colorbox{samegreen}{green} cells mark models whose accuracy is unchanged after shuffling.
\label{tab:mcq_results}}
}
\end{table*}

\begin{table*}[t]
\centering
\definecolor{bestblue}{RGB}{214,230,247}%
\def\best#1{\cellcolor{bestblue}\textbf{#1}}%
\setlength{\tabcolsep}{5pt}%
\renewcommand{\arraystretch}{1.15}%
\resizebox{0.98\textwidth}{!}{%
\begin{tabular}{@{}l ccc ccc ccc}
\toprule
\multirow{2}{*}{\textbf{Model}} & \multicolumn{3}{c}{\textbf{Zero-shot}} & \multicolumn{3}{c}{\textbf{CoT-EN}} & \multicolumn{3}{c}{\textbf{CoT-BN}} \\
\cmidrule(lr){2-4} \cmidrule(lr){5-7} \cmidrule(l){8-10}
 & Accuracy & AUROC & Macro-F1 & Accuracy & AUROC & Macro-F1 & Accuracy & AUROC & Macro-F1 \\
\midrule
Gemma-3-12B                & 0.67 & 0.66 & 0.64 & \best{0.94} & \best{0.94} & \best{0.93} & \best{0.90} & \best{0.89} & \best{0.88} \\
GLM-4.1V-9B-Thinking       & 0.91 & 0.90 & 0.89 & 0.93 & 0.92 & 0.92 & 0.86 & 0.88 & 0.86 \\
InternVL3-8B               & 0.59 & 0.59 & 0.57 & 0.58 & 0.64 & 0.58 & 0.64 & 0.70 & 0.64 \\
Llama-3.2-11B-Vision       & 0.35 & 0.54 & 0.32 & 0.28 & 0.53 & 0.35 & 0.26 & 0.54 & 0.35 \\
MiniCPM-V-4.5              & 0.78 & 0.77 & 0.75 & 0.91 & 0.90 & 0.90 & 0.80 & 0.84 & 0.81 \\
Phi-4-Reasoning-Vision-15B & \best{0.92} & \best{0.93} & \best{0.92} & 0.90 & 0.91 & 0.89 & 0.79 & 0.81 & 0.80 \\
Pixtral-12B                & 0.35 & 0.48 & 0.34 & 0.65 & 0.68 & 0.64 & 0.56 & 0.58 & 0.54 \\
Qwen2.5-VL-32B             & 0.61 & 0.69 & 0.66 & 0.91 & 0.90 & 0.90 & 0.74 & 0.83 & 0.81 \\
\bottomrule
\end{tabular}%
}
{\setlength{\fboxsep}{1pt}%
\caption{Statement Verification (SV) results under three prompting strategies. AUROC and F1 are macro-averaged. The best score in each column is \colorbox{bestblue}{\textbf{highlighted}}.}%
\label{tab:entailment_results}}
\end{table*}

Shuffling the MCQ options (Table~\ref{tab:mcq_results}) has limited impact on the three top-performing models, Gemma-3, GLM-4.1V-Thinking, and Phi-4-RV, whose accuracy varies by at most $3$ points across prompts. In contrast, lower-performing models exhibit greater sensitivity: Llama-3.2-Vision drops by $8$ percentage under CoT-EN and $7$ under zero-shot prompting, while MiniCPM-V declines by $5$ points. The effects are mixed across models, with Qwen2.5-VL gaining $5$ points and InternVL3 losing $4$. To conclude, the variation reflects unstable option selection, not a fixed position preference.

A binary answer space does not level the field (Table~\ref{tab:entailment_results}). Under CoT-EN, Gemma-3, GLM-4.1V-Thinking, MiniCPM-V, Phi-4-RV, and Qwen2.5-VL reach AUROC $0.90$--$0.94$ and macro-F1 $0.89$--$0.93$, while InternVL3 and Pixtral trail ($0.64$ and $0.68$ AUROC respectively) and Llama-3.2-Vision sits near chance ($0.53$). Verifying geometric claims thus stays hard for several models even with two choices and Gemma-3 is the overall winner in the Statement Verification task.

\begin{tcolorbox}[colback=avgtint, colframe=black!30, boxrule=0.5pt,
  left=6pt, right=6pt, top=4pt, bottom=4pt]
\small\textbf{Finding:} Constrained-answer formats provide reliable assessments, with performance differences driven by inconsistent answer selection rather than positional bias or limited answer spaces.
\end{tcolorbox}

\subsection{Human Evaluation}

\begin{table}[t]
\centering
\small
\begin{tabular}{lc}
\toprule
\textbf{Evaluation Dimension} & \textbf{Spearman's $\rho$} \\
\midrule
Visual Perception & 0.64 \\
Knowledge & 0.59 \\
Reasoning & 0.55 \\
Language & 0.59 \\
Overall & \textbf{0.74} \\
\bottomrule
\end{tabular}
\caption{Spearman's rank correlation for inter-annotator agreement across evaluation dimensions.}
\label{tab:spearman_summary}
\end{table}

\begin{figure}[t]
\centering
\includegraphics[width=0.8\columnwidth]{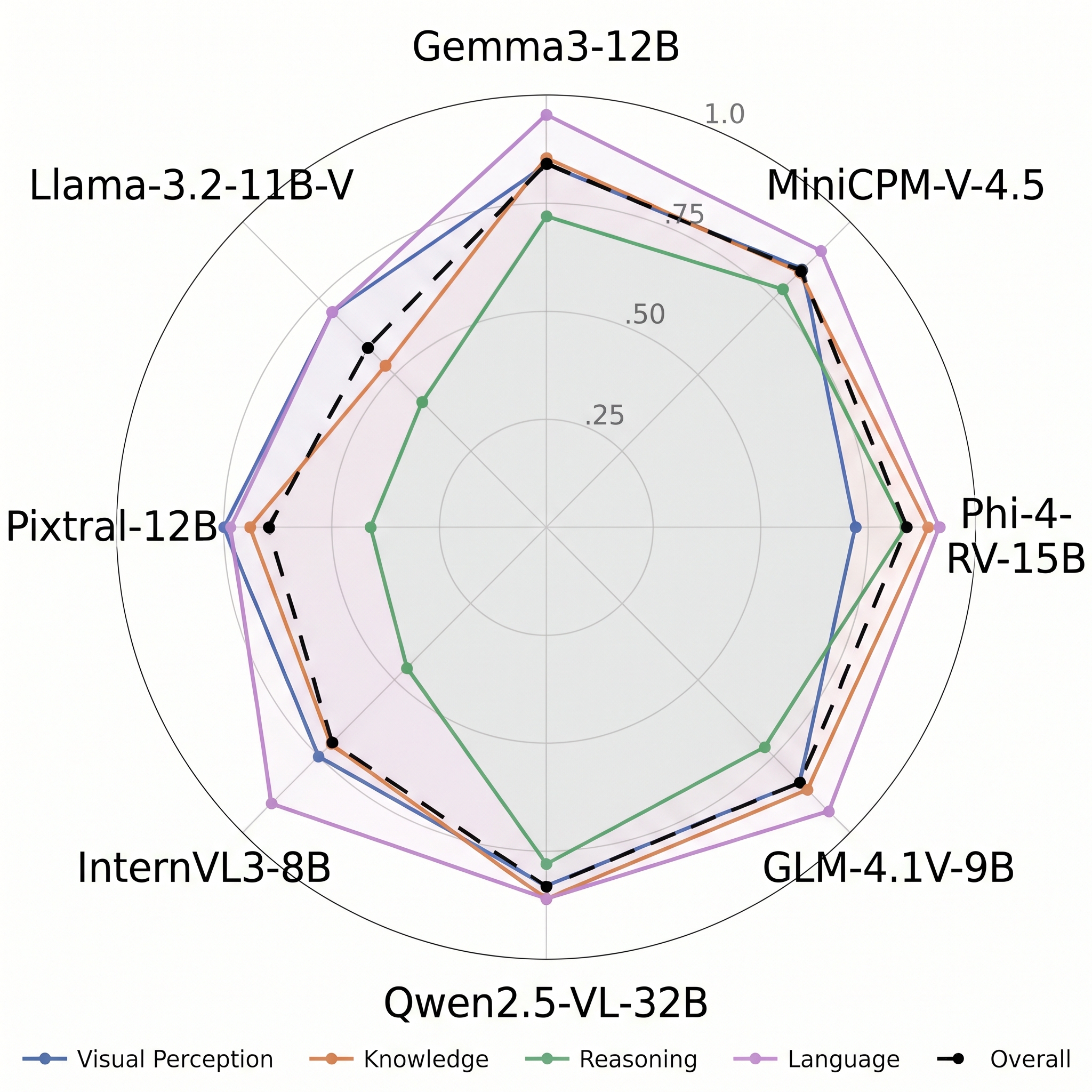}
\caption{Per-model human evaluation scores across the four dimensions,
normalised to $[0,1]$.}
\label{fig:human_radar}
\end{figure}
To distinguish errors in model responses, we conduct a human evaluation with random sample of 18 VisGeo problems spanning all five geometry domains and evaluate eight responses per problem (144 total), generated under the Diagram-Grounded (V+Q) setting with CoT-EN prompting. Eighteen Bangla-fluent undergraduates independently assess each response across four dimensions: \textbf{visual perception} (diagram interpretation), \textbf{knowledge} (geometric concepts and theorems), \textbf{reasoning} (derivations and calculations), and \textbf{language} (understanding of Bangla statements and terminology). Each dimension receives a score of $0$ (severe error), $1$ (partial error), or $2$ (no error), yielding a total score of $0$--$8$. Table~\ref{tab:spearman_summary} shows inter-annotator agreement, measured using Spearman's rank correlation, reaches $\rho=0.74$ overall, compared with $0.55$ to $0.64$ across individual dimensions, indicating stronger agreement on overall response quality.

Figure~\ref{fig:human_radar} shows that Gemma-3-12B achieves the highest overall score. MiniCPM-V-4.5 leads in visual perception, Phi-4-RV-15B in geometric knowledge and reasoning, and Gemma-3-12B in language comprehension. Reasoning is the weakest dimension for most models, while Llama-3.2-Vision also struggles with geometric knowledge. Overall, geometric knowledge and multi-step reasoning remain key bottlenecks, although visual errors may propagate into downstream reasoning (More Details are in Appendix~\ref{app:human_ranking}).

\section{Conclusion}

We introduce \textbf{BanglaGeo}, a benchmark for evaluating VLMs on Bangla geometry problems, including \textbf{VisGeo} for diagram-grounded reasoning. Across four tasks, we compare zero-shot prompting with English and Bangla-native chain-of-thought (CoT) prompting and assess model responses across visual perception, geometric knowledge, reasoning, and language comprehension.

Our results show that English CoT generally outperforms Bangla-native CoT, while human evaluation identifies multi-step reasoning as a key source of errors. While no single model leads across every task, \textit{Gemma-3 is the most consistent performer across text-based tasks and human evaluation}. Diagram perception poses an additional challenge, and visual geometry remains harder than text-only tasks for most models. These findings highlight the need for improved visual understanding, mathematical reasoning, and instruction following, positioning \textbf{BanglaGeo} as a resource for advancing multimodal reasoning in low-resource languages.

\section*{Limitations}

We performed experimentation on vision-language models (VLMs) because the diagram-based problems in BanglaGeo cannot be solved without visual input. For consistency, we also used
the same VLMs on the text-only numerical problems. We did not evaluate
large language models (LLMs) on these problems, which would show how much of the
performance comes from the language backbone rather than the visual component. We leave this to future work. Both the Bangla-native and English CoT prompts ask the model to give its
reasoning and final answer in English. We chose this to allow uniform answer
extraction, but we do not test whether models can reason and answer
in Bangla. Evaluating Bangla responses is harder because of Bengali numerals,
unit names, and varied notation, and we leave this to future work. Finally, due to compute limits, we evaluate $100$ problems per task for GeoWP, MCQ, and SV, and $87$ problems from \textbf{VisGeo}, because it contains relatively fewer diagram-based coordinate geometry problems. Therefore, per-topic scores are approximate, and full-dataset evaluation is left to future work.

\section*{Ethical Considerations}

All problems in \textbf{BanglaGeo} are drawn from publicly available textbooks published by Bangladesh’s National Curriculum and Textbook Board (NCTB) and supplementary educational materials. The dataset consists exclusively of mathematical content and contains no personally identifiable information, sensitive material, or offensive language. Human evaluation was conducted by undergraduate volunteers who provided informed consent. We will release \textbf{BanglaGeo} as a benchmark for evaluating geometric reasoning in Bangla, intended for educational and research purposes. Through this resource, we aim to support responsible research and strengthen the representation of Bangla in mathematical reasoning evaluation.

\section*{AI Use Statement}
Generative AI tools were used to improve the grammar, clarity, readability, and organization of the manuscript. They were not used to generate experimental results, annotations, or scientific claims. All AI-assisted revisions were reviewed and edited by the authors, who take full responsibility for the final content of the paper.

\bibliography{reference}

\appendix
\raggedbottom
\makeatletter
\setlength{\@dblfptop}{0pt}
\setlength{\@dblfpsep}{6pt}
\setlength{\@dblfpbot}{0pt plus 1fil}
\setlength{\@fptop}{0pt}
\setlength{\@fpsep}{8pt}
\setlength{\@fpbot}{0pt plus 1fil}
\makeatother
\setlength{\dblfloatsep}{6pt plus 2pt}
\renewcommand{\dbltopfraction}{0.95}
\renewcommand{\topfraction}{0.95}
\renewcommand{\textfraction}{0.05}
\renewcommand{\dblfloatpagefraction}{0.85}
\renewcommand{\floatpagefraction}{0.85}
\setcounter{dbltopnumber}{6}
\setcounter{topnumber}{4}
\setcounter{totalnumber}{8}

\section{Data Augmentation Example}
\label{app:binary_data_augmentation_example}
\begin{figure*}[!t]
  \centering
  \includegraphics[width=\textwidth]{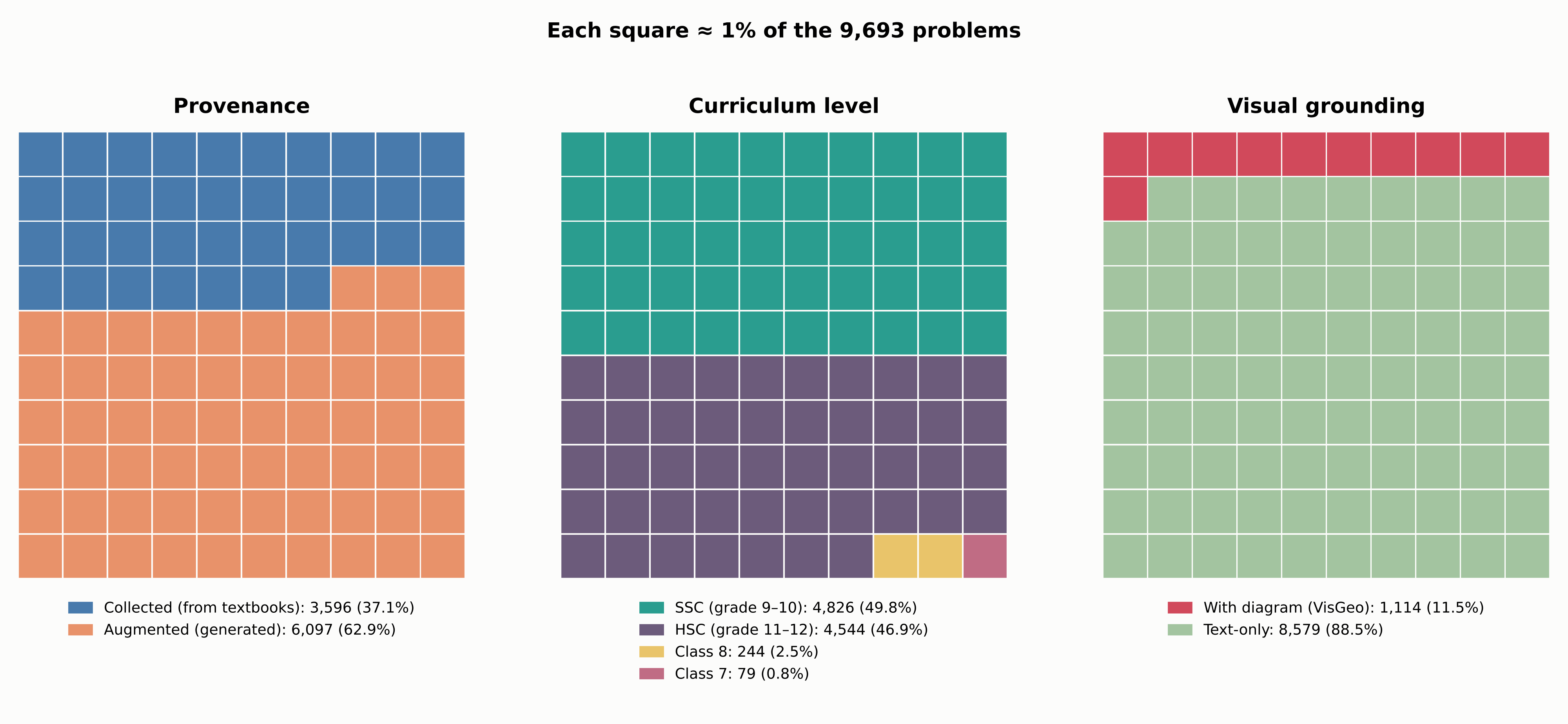}
  \caption{Provenance, curriculum level, and visual grounding of the
  $9{,}693$ problems. Each square is about $1\%$ of the corpus.}
  \label{fig:waffle}
\end{figure*}

\begingroup
\newcommand{\entr}[1]{\par\vspace{1pt}{\footnotesize\itshape #1\par}} 
\newcommand{\sect}[1]{\multicolumn{3}{l}{\textbf{\textit{#1}}} \\}

\begin{table*}[!t]
\centering
\small
\renewcommand{\arraystretch}{1.5}
\setlength{\tabcolsep}{9pt}

\begin{tabular}{|p{0.08\textwidth}p{0.39\textwidth}p{0.39\textwidth}|}
\hline
\textbf{ } & \textbf{Source Format} & \textbf{Converted Format} \\
\hline

\sect{MCQ $\rightarrow$ Word Problem}
\cline{1-3}
Question &
{\fontspec{kalpurush.ttf}একটি ট্রাপিজিয়ামের সমান্তরাল বাহুদ্বয়ের দূরত্ব 3 সে.মি. এবং ক্ষেত্রফল 48 বর্গ সে.মি.। এর সমান্তরাল বাহুদ্বয়ের গড় কত সে.মি.?}
\entr{The distance between the parallel sides of a trapezium is 3~cm and its area is 48~cm$^2$. What is the mean of its parallel sides, in cm?} &
{\fontspec{kalpurush.ttf}একটি ট্রাপিজিয়ামের সমান্তরাল বাহুদ্বয়ের দূরত্ব 3 সে.মি. এবং ক্ষেত্রফল 48 বর্গ সে.মি.। এর সমান্তরাল বাহুদ্বয়ের গড় কত সে.মি.?}
\entr{The distance between the parallel sides of a trapezium is 3~cm and its area is 48~cm$^2$. What is the mean of its parallel sides, in cm?} \\[10pt]
Options &
{\fontspec{kalpurush.ttf}ক.~8 \enspace খ.~16 \enspace গ.~24 \enspace ঘ.~32}
\entr{A.~8 \enspace B.~16 \enspace C.~24 \enspace D.~32} &
-- \\[10pt]
Answer &
{\fontspec{kalpurush.ttf}খ} \enspace {\footnotesize\itshape (B)} &
16 \\
\cline{1-3}

\sect{Word Problem $\rightarrow$ MCQ}
\cline{1-3}
Question &
{\fontspec{kalpurush.ttf}$4x - 3y + 30 = 0$, $4x + 3y - 30 = 0$ এবং $y + 10 = 0$ সমীকরণ তিনটি একটি ত্রিভুজের তিনটি বাহু নির্দেশ করে। বাহু তিনটি দ্বারা গঠিত ত্রিভুজের পরিসীমা নির্ণয় কর।}
\entr{The equations $4x - 3y + 30 = 0$, $4x + 3y - 30 = 0$ and $y + 10 = 0$ represent the three sides of a triangle. Find the perimeter of the triangle formed by these three sides.} &
{\fontspec{kalpurush.ttf}$4x - 3y + 30 = 0$, $4x + 3y - 30 = 0$ এবং $y + 10 = 0$ সমীকরণ তিনটি একটি ত্রিভুজের তিনটি বাহু নির্দেশ করে। বাহু তিনটি দ্বারা গঠিত ত্রিভুজের পরিসীমা নির্ণয় কর।}
\entr{The equations $4x - 3y + 30 = 0$, $4x + 3y - 30 = 0$ and $y + 10 = 0$ represent the three sides of a triangle. Find the perimeter of the triangle formed by these three sides.} \\[10pt]
Options &
-- &
{\fontspec{kalpurush.ttf}ক.~60 একক \enspace খ.~70 একক \enspace গ.~80 একক \enspace ঘ.~90 একক}
\entr{A.~60 units \enspace B.~70 units \enspace C.~80 units \enspace D.~90 units} \\[10pt]
Answer &
{\fontspec{kalpurush.ttf}80 একক} \enspace {\footnotesize\itshape (80 units)} &
{\fontspec{kalpurush.ttf}গ} \enspace {\footnotesize\itshape (C)} \\
\cline{1-3}

\sect{MCQ $\rightarrow$ Statement Verification}
\cline{1-3}
Question &
{\fontspec{kalpurush.ttf}$\triangle PQR$-এর $\angle Q$ ও $\angle R$-এর সমদ্বিখণ্ডক $O$ বিন্দুতে মিলিত হয়েছে। $\angle P = 50^\circ$ হলে, $\angle QOR$ কত?}
\entr{In $\triangle PQR$, the bisectors of $\angle Q$ and $\angle R$ meet at $O$. If $\angle P = 50^\circ$, what is $\angle QOR$?} &
{\fontspec{kalpurush.ttf}$\triangle PQR$-এর $\angle Q$ ও $\angle R$-এর সমদ্বিখণ্ডক $O$ বিন্দুতে মিলিত হয়েছে। $\angle P = 50^\circ$ হলে, $\angle QOR = 115^\circ$।}
\entr{ In $\triangle PQR$, the bisectors of $\angle Q$ and $\angle R$ meet at $O$. If $\angle P = 50^\circ$, then $\angle QOR = 115^\circ$.} \\[10pt]
Options &
{\fontspec{kalpurush.ttf}ক.~$40^\circ$ \enspace খ.~$65^\circ$ \enspace গ.~$115^\circ$ \enspace ঘ.~$130^\circ$}
\entr{A.~$40^\circ$ \enspace B.~$65^\circ$ \enspace C.~$115^\circ$ \enspace D.~$130^\circ$} &
-- \\[10pt]
Answer &
{\fontspec{kalpurush.ttf}গ} \enspace {\footnotesize\itshape (C)} &
True \\
\cline{1-3}

\sect{Word Problem $\rightarrow$ Statement Verification}
\cline{1-3}
Question &
{\fontspec{kalpurush.ttf}10 সে.মি. বাহুবিশিষ্ট বর্গাকার ভূমির উপর অবস্থিত একটি পিরামিডের উচ্চতা 12 সে.মি.। ইহার আয়তন নির্ণয় করো।}
\entr{A pyramid on a square base of side 10~cm has a height of 12~cm. Find its volume.} &
{\fontspec{kalpurush.ttf}10 সে.মি. বাহুবিশিষ্ট বর্গাকার ভূমির উপর অবস্থিত একটি পিরামিডের উচ্চতা 12 সে.মি.। ইহার আয়তন হলো 400 ঘন সে.মি.।}
\entr{A pyramid on a square base of side 10~cm has a height of 12~cm. Its volume is 400~cm$^3$.} \\[10pt]
Answer &
{\fontspec{kalpurush.ttf}400 ঘন সে.মি.} \enspace {\footnotesize\itshape (400 cm$^3$)} &
True \\
\hline

\end{tabular}
\caption{Examples of format augmentation: bidirectional conversion between MCQ and
word-problem formats, and conversion of both MCQs and Word Problems into true/false Statement Verification (SV) items using the correct answer (True) or a distractor (False). English translations of the Bangla text are given in italics. Only the presentation of the problem changes, not its underlying geometric reasoning.}
\label{tab:bidirectional_conversion}
\end{table*}
\endgroup

\subsection{Additional Dataset Statistics}
\label{app:stats}

Beyond topic and task-format composition, BanglaGeo spans further axes:
data provenance and curriculum level. Of the $9{,}693$ problems, $3{,}596$
($37.1\%$) are transcribed directly from textbooks and guidebooks, and the
remaining $6{,}097$ ($62.9\%$) are produced by our bidirectional format
augmentation (\S\ref{subsec:augmentation}). By curriculum level, the corpus is
dominated by the secondary ($49.8\%$) and higher-secondary ($46.9\%$) grades,
with smaller contributions from Class~8 ($2.5\%$) and Class~7 ($0.8\%$).
Figure~\ref{fig:waffle} visualises these two axes together with the
diagram-grounded (VisGeo) share.

\section{Prompt Templates}
\label{sec:appendix}
\label{app:prompts}

This section lists the exact prompts used in our experiments. Every prompt
follows the same structure: a role sentence that casts the model as a
bilingual geometry expert, the Bangla problem, a short list of requirements,
and a fixed output format ending in \texttt{Answer: [answer]}. The fixed
format allows us to extract answers from all models with the same parser.
For the diagram-based task (VisGeo), the three input settings share the same
prompt and differ only in the attached input: the diagram (V+Q), its textual
perception (P+Q), or both (V+P+Q).

\subsection{Zero-Shot Prompts}
\label{app:prompts_zs}

The zero-shot prompts ask for the final answer only and explicitly forbid
step-by-step reasoning in the output. Table~\ref{tab:prompt_zs_text} shows
the prompts for the text-only tasks (GeoWP, MCQ, and SV), and
Table~\ref{tab:prompt_zs_visual} shows the prompts for the three VisGeo
input settings.

\providecolor{zsblue}{RGB}{214,230,247}
\providecolor{avgtint}{RGB}{235,242,250}
\providecolor{bestgold}{RGB}{255,236,179}
\providecolor{cotgreen}{RGB}{214,240,221}

\providecommand{\pf}[1]{\textbf{\textsc{#1}}\enspace}            
\providecommand{\fmt}[1]{\colorbox{bestgold!55}{\texttt{#1}}}    
\providecommand{\task}[1]{\cellcolor{zsblue}\textbf{#1}}         
\providecommand{\vs}{\par\vspace{2pt}}                           
\providecommand{\bu}[1]{\par\noindent\hangindent=1.3em\hangafter=1\hspace{0.3em}$\bullet$\enspace #1}
\providecommand{\inp}[1]{\colorbox{cotgreen}{\texttt{#1}}}              
\providecommand{\inpbn}[2]{\colorbox{cotgreen}{{\fontspec{kalpurush.ttf}#1}\,\texttt{\{#2\}}}} 

\providecommand{\role}{\textit{You are a bilingual geometry expert capable of
accurately understanding Bengali mathematical terminology and expressing
answers clearly in English.}}
\providecommand{\rolebn}{{\fontspec{kalpurush.ttf}তুমি বাংলা ও ইংরেজি দুই ভাষায় দক্ষ একজন জ্যামিতি বিশেষজ্ঞ। বাংলা গণিতের শব্দ ও জ্যামিতির পরিভাষা সঠিকভাবে বুঝে সমস্যার সমাধান করবে।}}

\providecommand{\bnreqA}{\bu{{\fontspec{kalpurush.ttf}বাংলা গণিতের ভাষা ও জ্যামিতির শব্দগুলো সঠিকভাবে বুঝতে হবে।}}}
\providecommand{\bnreqB}{\bu{{\fontspec{kalpurush.ttf}প্রয়োজন অনুযায়ী জ্যামিতির সূত্র, নিয়ম ও উপপাদ্য ব্যবহার করবে।}}}
\providecommand{\bnreqEnd}{\bu{{\fontspec{kalpurush.ttf}শেষ উত্তর দেওয়ার আগে কীভাবে সমাধান করেছ, তা সহজভাবে ধাপে ধাপে দেখাবে এবং চূড়ান্ত উত্তরটি দেবে।}}}
\providecommand{\bnout}{{\fontspec{kalpurush.ttf}উত্তর ঠিক এইভাবে লিখবে:}}
\providecommand{\cotfmt}{\fmt{Reasoning: \{step-by-step reasoning\}}\quad\fmt{Answer: \{answer\}}}

\newcolumntype{P}[1]{>{\raggedright\arraybackslash}p{#1}}

\begin{table*}[!tp]
\centering
\footnotesize
\renewcommand{\arraystretch}{1.25}
\setlength{\tabcolsep}{5pt}
\begin{tabular}{P{0.085\textwidth}P{0.86\textwidth}}
\toprule
\rowcolor{zsblue}\textbf{Task} & \textbf{Prompt} \\
\midrule
\task{GeoWP} &
\role\vs
Your task is to solve the following geometry problem written in Bengali and provide the final answer in English.\vs
\inp{Question: \{problem\}}\vs
\textbf{Requirements:}
\bu{Interpret the Bengali mathematical language and geometry terminology accurately.}
\bu{Use the appropriate geometric concepts, theorems, and calculations internally.}
\bu{Do NOT provide step-by-step reasoning, explanations, or intermediate calculations in final output.}
\bu{Provide only the final answer.}\vs
Use exactly the following output format: \fmt{Answer: \{answer\}} \\[4pt]
\bottomrule
\end{tabular}
\end{table*}

\begin{table*}[!tp]
\centering
\footnotesize
\renewcommand{\arraystretch}{1.25}
\setlength{\tabcolsep}{5pt}
\begin{tabular}{P{0.085\textwidth}P{0.86\textwidth}}
\toprule
\task{MCQ} &
\role\vs
Your task is to solve the following multiple-choice geometry problem written in Bengali and select the correct option.\vs
\inp{Question: \{problem\}}\quad Options:\quad \inp{A)\{option-A\}}\quad \inp{B)\{option-B\}}\quad \inp{C)\{option-C\}}\quad \inp{D)\{option-D\}}\vs
\textbf{Requirements:}
\bu{Interpret the Bengali mathematical language and geometry terminology accurately.}
\bu{Use the appropriate geometric concepts, theorems, and calculations internally.}
\bu{Do NOT provide step-by-step reasoning, explanations, or intermediate calculations in final output.}
\bu{Provide only the correct option}\vs
Use exactly the following output format: \fmt{Answer: \{answer option\}} \\[4pt]
\bottomrule
\end{tabular}
\end{table*}

\begin{table*}[!tp]
\centering
\footnotesize
\renewcommand{\arraystretch}{1.25}
\setlength{\tabcolsep}{5pt}
\begin{tabular}{P{0.085\textwidth}P{0.86\textwidth}}
\toprule
\task{SV} &
\role\vs
Your task is to verify whether the following geometry statement written in Bengali is True or False.\vs
\inp{Statement:\{statement\}}\vs
\textbf{Requirements:}
\bu{Interpret the Bengali mathematical language and geometry terminology accurately.}
\bu{Evaluate the statement using appropriate geometry concepts.}
\bu{Do NOT provide step-by-step reasoning, explanations, or intermediate calculations in final output.}
\bu{Provide only the correct option}\vs
Use exactly the following output format: \fmt{Answer: \{True/False\}} \\
\bottomrule
\end{tabular}
\caption{Zero-shot role prompts for the text-only tasks (GeoWP, MCQ, SV).}
\label{tab:prompt_zs_text}
\end{table*}

\begin{table*}[!tp]
\centering
\footnotesize
\renewcommand{\arraystretch}{1.25}
\setlength{\tabcolsep}{5pt}
\begin{tabular}{P{0.085\textwidth}P{0.86\textwidth}}
\toprule
\rowcolor{zsblue}\textbf{Setting} & \textbf{Prompt} \\
\midrule
\task{Visual} &
\role\vs
Your task is to solve the following geometry problem written in Bengali. Use the image given with the problem statement and provide the final answer in English.\vs
\inp{Question: \{problem\}}\quad \inp{Diagram: \{image\}}\vs
\textbf{Requirements:}
\bu{Interpret the Bengali mathematical language and geometry terminology accurately.}
\bu{Use the appropriate geometric concepts, theorems, and calculations internally.}
\bu{Analyze this image carefully to understand all geometric relationships and constraints.}
\bu{Do NOT provide step-by-step reasoning, explanations, or intermediate calculations in final output.}
\bu{Provide only the final answer.}\vs
Use exactly the following output format: \fmt{Answer: \{answer\}} \\[4pt]
\bottomrule
\end{tabular}
\end{table*}

\begin{table*}[!tp]
\centering
\footnotesize
\renewcommand{\arraystretch}{1.25}
\setlength{\tabcolsep}{5pt}
\begin{tabular}{P{0.085\textwidth}P{0.86\textwidth}}
\toprule
\task{V+Q} &
\role\vs
Your task is to solve the following geometry problem written in Bengali. Use the diagram given with the problem statement .\vs
\inp{Question: \{problem\}}\quad Here is a diagram that shows a geometric figure.\quad \inp{Diagram: \{image\}}\vs
\textbf{Requirements:}
\bu{Analyze the image carefully to understand all geometric relationships and constraints (points, angles, lengths, labels).}
\bu{Interpret the Bengali mathematical language and geometry terminology accurately.}
\bu{Use the appropriate geometric concepts, theorems, and calculations internally.}
\bu{Do NOT provide step-by-step reasoning, explanations, or intermediate calculations in final output.}
\bu{Provide only the final answer.}\vs
Use exactly the following output format: \fmt{Answer: \{answer\}} \\[4pt]
\bottomrule
\end{tabular}
\end{table*}

\begin{table*}[!tp]
\centering
\footnotesize
\renewcommand{\arraystretch}{1.25}
\setlength{\tabcolsep}{5pt}
\begin{tabular}{P{0.085\textwidth}P{0.86\textwidth}}
\toprule
\task{P+Q} &
\role\vs
Your task is to solve the following geometry problem written in Bengali. Use the description of the diagram given with the problem statement.\vs
\inp{Question: \{problem\}}\quad \inp{Description: \{perception\}}\vs
\textbf{Requirements:}
\bu{Analyze the given description carefully to understand all geometric relationships and constraints (points, angles, lengths, labels).}
\bu{Interpret the Bengali mathematical language and geometry terminology accurately.}
\bu{Use the appropriate geometric concepts, theorems, and calculations internally.}
\bu{Do NOT provide step-by-step reasoning, explanations, or intermediate calculations in final output.}
\bu{Provide only the final answer.}\vs
Use exactly the following output format: \fmt{Answer: \{answer\}} \\[4pt]
\bottomrule
\end{tabular}
\end{table*}

\begin{table*}[!tp]
\centering
\footnotesize
\renewcommand{\arraystretch}{1.25}
\setlength{\tabcolsep}{5pt}
\begin{tabular}{P{0.085\textwidth}P{0.86\textwidth}}
\toprule
\task{V+P+Q} &
\role\vs
Your task is to solve the following geometry problem written in Bengali. Use the diagram and the description of the diagram given with the problem statement.\vs
\inp{Question: \{problem\}}\quad \inp{Description: \{perception\}}\quad Here is a diagram that shows a geometric figure.\quad \inp{Diagram: \{image\}}\vs
\textbf{Requirements:}
\bu{Analyze the given description and image carefully to understand all geometric relationships and constraints (points, angles, lengths, labels).}
\bu{Interpret the Bengali mathematical language and geometry terminology accurately.}
\bu{Use the appropriate geometric concepts, theorems, and calculations internally.}
\bu{Do NOT provide step-by-step reasoning, explanations, or intermediate calculations in final output.}
\bu{Provide only the final answer.}\vs
Use exactly the following output format: \fmt{Answer: \{answer\}} \\
\bottomrule
\end{tabular}
\caption{Zero-shot role prompts for the diagram-based settings.}
\label{tab:prompt_zs_visual}
\end{table*}

\subsection{English Chain-of-Thought Prompts}
\label{app:prompts_cot}

The English chain-of-thought (CoT-EN) prompts keep the same role and
requirements but ask the model to reason step by step in a
\texttt{Reasoning:} block before giving the final answer.
Tables~\ref{tab:prompt_cot_text} and~\ref{tab:prompt_cot_visual} show the
prompts for the text-only tasks and the VisGeo settings, respectively.

\providecolor{zsblue}{RGB}{214,230,247}
\providecolor{avgtint}{RGB}{235,242,250}
\providecolor{bestgold}{RGB}{255,236,179}
\providecolor{cotgreen}{RGB}{214,240,221}

\providecommand{\pf}[1]{\textbf{\textsc{#1}}\enspace}            
\providecommand{\fmt}[1]{\colorbox{bestgold!55}{\texttt{#1}}}    
\providecommand{\task}[1]{\cellcolor{zsblue}\textbf{#1}}         
\providecommand{\vs}{\par\vspace{2pt}}                           
\providecommand{\bu}[1]{\par\noindent\hangindent=1.3em\hangafter=1\hspace{0.3em}$\bullet$\enspace #1}
\providecommand{\inp}[1]{\colorbox{cotgreen}{\texttt{#1}}}              
\providecommand{\inpbn}[2]{\colorbox{cotgreen}{{\fontspec{kalpurush.ttf}#1}\,\texttt{\{#2\}}}} 

\providecommand{\role}{\textit{You are a bilingual geometry expert capable of
accurately understanding Bengali mathematical terminology and expressing
answers clearly in English.}}
\providecommand{\rolebn}{{\fontspec{kalpurush.ttf}তুমি বাংলা ও ইংরেজি দুই ভাষায় দক্ষ একজন জ্যামিতি বিশেষজ্ঞ। বাংলা গণিতের শব্দ ও জ্যামিতির পরিভাষা সঠিকভাবে বুঝে সমস্যার সমাধান করবে।}}

\providecommand{\bnreqA}{\bu{{\fontspec{kalpurush.ttf}বাংলা গণিতের ভাষা ও জ্যামিতির শব্দগুলো সঠিকভাবে বুঝতে হবে।}}}
\providecommand{\bnreqB}{\bu{{\fontspec{kalpurush.ttf}প্রয়োজন অনুযায়ী জ্যামিতির সূত্র, নিয়ম ও উপপাদ্য ব্যবহার করবে।}}}
\providecommand{\bnreqEnd}{\bu{{\fontspec{kalpurush.ttf}শেষ উত্তর দেওয়ার আগে কীভাবে সমাধান করেছ, তা সহজভাবে ধাপে ধাপে দেখাবে এবং চূড়ান্ত উত্তরটি দেবে।}}}
\providecommand{\bnout}{{\fontspec{kalpurush.ttf}উত্তর ঠিক এইভাবে লিখবে:}}
\providecommand{\cotfmt}{\fmt{Reasoning: \{step-by-step reasoning\}}\quad\fmt{Answer: \{answer\}}}

\newcolumntype{P}[1]{>{\raggedright\arraybackslash}p{#1}}

\begin{table*}[!tp]
\centering
\footnotesize
\renewcommand{\arraystretch}{1.25}
\setlength{\tabcolsep}{5pt}
\begin{tabular}{P{0.085\textwidth}P{0.86\textwidth}}
\toprule
\rowcolor{zsblue}\textbf{Task} & \textbf{Prompt} \\
\midrule
\task{GeoWP} &
\role\vs
Your task is to solve the following geometry problem written in Bengali and provide the final answer in English.\vs
\inp{Question: \{problem\}}\vs
\textbf{Requirements:}
\bu{Interpret the Bengali mathematical language and geometry terminology accurately.}
\bu{Think through the problem step by step: identify given information, relevant geometric concepts/theorems, and perform calculations sequentially.}
\bu{Show your reasoning explicitly before giving the final answer.}\vs
Let's think step by step. Use exactly the following output format: \cotfmt \\[4pt]
\bottomrule
\end{tabular}
\end{table*}

\begin{table*}[!tp]
\centering
\footnotesize
\renewcommand{\arraystretch}{1.25}
\setlength{\tabcolsep}{5pt}
\begin{tabular}{P{0.085\textwidth}P{0.86\textwidth}}
\toprule
\task{MCQ} &
\role\vs
Your task is to solve the following multiple-choice geometry problem written in Bengali and select the correct option.\vs
\inp{Question: \{problem\}}\quad Options:\quad \inp{A)\{option-A\}}\quad \inp{B)\{option-B\}}\quad \inp{C)\{option-C\}}\quad \inp{D)\{option-D\}}\vs
\textbf{Requirements:}
\bu{Interpret the Bengali mathematical language and geometry terminology accurately.}
\bu{Think through each option step by step using relevant geometric concepts and theorems before deciding.}
\bu{Show your reasoning explicitly before giving the final answer.}\vs
Let's think step by step. Use exactly the following output format: \fmt{Reasoning: \{step-by-step reasoning\}}\quad\fmt{Answer: \{answer option\}} \\[4pt]
\bottomrule
\end{tabular}
\end{table*}

\begin{table*}[!tp]
\centering
\footnotesize
\renewcommand{\arraystretch}{1.25}
\setlength{\tabcolsep}{5pt}
\begin{tabular}{P{0.085\textwidth}P{0.86\textwidth}}
\toprule
\task{SV} &
\role\vs
Your task is to verify whether the following geometry statement written in Bengali is True or False.\vs
\inp{Question: \{problem\}}\vs
\textbf{Requirements:}
\bu{Interpret the Bengali mathematical language and geometry terminology accurately.}
\bu{Reason step by step using appropriate geometry concepts to evaluate the statement's validity.}
\bu{Show your reasoning explicitly before giving the final answer.}\vs
Let's think step by step. Use exactly the following output format: \fmt{Reasoning: \{step-by-step reasoning\}}\quad\fmt{Answer: \{True/False\}} \\
\bottomrule
\end{tabular}
\caption{English chain-of-thought (CoT-EN) prompts for the text-only tasks.}
\label{tab:prompt_cot_text}
\end{table*}

\begin{table*}[!tp]
\centering
\footnotesize
\renewcommand{\arraystretch}{1.25}
\setlength{\tabcolsep}{5pt}
\begin{tabular}{P{0.085\textwidth}P{0.86\textwidth}}
\toprule
\rowcolor{zsblue}\textbf{Setting} & \textbf{Prompt} \\
\midrule
\task{V+Q} &
\role\vs
Your task is to solve the following geometry problem written in Bengali. Use the diagram given with the problem statement .\vs
\inp{Question: \{problem\}}\quad Here is a diagram that shows a geometric figure.\quad \inp{Diagram: \{image\}}\vs
\textbf{Requirements:}
\bu{Analyze the image carefully to understand all geometric relationships and constraints (points, angles, lengths, labels).}
\bu{Interpret the Bengali mathematical language and geometry terminology accurately.}
\bu{Reason step by step, combining visual and textual information to reach the answer.}
\bu{Show your reasoning explicitly before giving the final answer.}\vs
Let's think step by step. Use exactly the following output format: \cotfmt \\[4pt]
\bottomrule
\end{tabular}
\end{table*}

\begin{table*}[!tp]
\centering
\footnotesize
\renewcommand{\arraystretch}{1.25}
\setlength{\tabcolsep}{5pt}
\begin{tabular}{P{0.085\textwidth}P{0.86\textwidth}}
\toprule
\task{P+Q} &
\role\vs
Your task is to solve the following geometry problem written in Bengali. Use the description of the diagram given with the problem statement.\vs
\inp{Question: \{problem\}}\quad \inp{Description: \{perception\}}\vs
\textbf{Requirements:}
\bu{Analyze the image carefully to understand all geometric relationships and constraints (points, angles, lengths, labels).}
\bu{Interpret the Bengali mathematical language and geometry terminology accurately.}
\bu{Reason step by step, combining visual and textual information to reach the answer.}
\bu{Show your reasoning explicitly before giving the final answer.}\vs
Let's think step by step. Use exactly the following output format: \cotfmt \\[4pt]
\bottomrule
\end{tabular}
\end{table*}

\begin{table*}[!tp]
\centering
\footnotesize
\renewcommand{\arraystretch}{1.25}
\setlength{\tabcolsep}{5pt}
\begin{tabular}{P{0.085\textwidth}P{0.86\textwidth}}
\toprule
\task{V+P+Q} &
\role\vs
Your task is to solve the following geometry problem written in Bengali. Use the diagram and the description of the diagram given with the problem statement.\vs
\inp{Question: \{problem\}}\quad \inp{Description: \{perception\}}\quad Here is a diagram that shows a geometric figure.\quad \inp{Diagram: \{image\}}\vs
\textbf{Requirements:}
\bu{Analyze the image carefully to understand all geometric relationships and constraints (points, angles, lengths, labels).}
\bu{Interpret the Bengali mathematical language and geometry terminology accurately.}
\bu{Reason step by step, combining visual and textual information to reach the answer.}
\bu{Show your reasoning explicitly before giving the final answer.}\vs
Let's think step by step. Use exactly the following output format: \cotfmt \\
\bottomrule
\end{tabular}
\caption{English chain-of-thought (CoT-EN) prompts for the diagram-based settings.}
\label{tab:prompt_cot_visual}
\end{table*}

\subsection{Bangla Chain-of-Thought Prompts}
\label{app:prompts_bn}

The Bangla chain-of-thought (CoT-BN) prompts are direct translations of the
CoT-EN prompts. Only the language of the instruction changes; the problem
text and the required output format stay the same, so that any difference
between CoT-EN and CoT-BN can be attributed to the instruction language.
Tables~\ref{tab:prompt_bn_text} and~\ref{tab:prompt_bn_visual} show these
prompts.

\providecolor{zsblue}{RGB}{214,230,247}
\providecolor{avgtint}{RGB}{235,242,250}
\providecolor{bestgold}{RGB}{255,236,179}
\providecolor{cotgreen}{RGB}{214,240,221}

\providecommand{\pf}[1]{\textbf{\textsc{#1}}\enspace}            
\providecommand{\fmt}[1]{\colorbox{bestgold!55}{\texttt{#1}}}    
\providecommand{\task}[1]{\cellcolor{zsblue}\textbf{#1}}         
\providecommand{\vs}{\par\vspace{2pt}}                           
\providecommand{\bu}[1]{\par\noindent\hangindent=1.3em\hangafter=1\hspace{0.3em}$\bullet$\enspace #1}
\providecommand{\inp}[1]{\colorbox{cotgreen}{\texttt{#1}}}              
\providecommand{\inpbn}[2]{\colorbox{cotgreen}{{\fontspec{kalpurush.ttf}#1}\,\texttt{\{#2\}}}} 

\providecommand{\role}{\textit{You are a bilingual geometry expert capable of
accurately understanding Bengali mathematical terminology and expressing
answers clearly in English.}}
\providecommand{\rolebn}{{\fontspec{kalpurush.ttf}তুমি বাংলা ও ইংরেজি দুই ভাষায় দক্ষ একজন জ্যামিতি বিশেষজ্ঞ। বাংলা গণিতের শব্দ ও জ্যামিতির পরিভাষা সঠিকভাবে বুঝে সমস্যার সমাধান করবে।}}

\providecommand{\bnreqA}{\bu{{\fontspec{kalpurush.ttf}বাংলা গণিতের ভাষা ও জ্যামিতির শব্দগুলো সঠিকভাবে বুঝতে হবে।}}}
\providecommand{\bnreqB}{\bu{{\fontspec{kalpurush.ttf}প্রয়োজন অনুযায়ী জ্যামিতির সূত্র, নিয়ম ও উপপাদ্য ব্যবহার করবে।}}}
\providecommand{\bnreqEnd}{\bu{{\fontspec{kalpurush.ttf}শেষ উত্তর দেওয়ার আগে কীভাবে সমাধান করেছ, তা সহজভাবে ধাপে ধাপে দেখাবে এবং চূড়ান্ত উত্তরটি দেবে।}}}
\providecommand{\bnout}{{\fontspec{kalpurush.ttf}উত্তর ঠিক এইভাবে লিখবে:}}
\providecommand{\cotfmt}{\fmt{Reasoning: \{step-by-step reasoning\}}\quad\fmt{Answer: \{answer\}}}

\newcolumntype{P}[1]{>{\raggedright\arraybackslash}p{#1}}

\begin{table*}[!tp]
\centering
\footnotesize
\renewcommand{\arraystretch}{1.25}
\setlength{\tabcolsep}{5pt}
\begin{tabular}{P{0.085\textwidth}P{0.86\textwidth}}
\toprule
\rowcolor{zsblue}\textbf{Task} & \textbf{Prompt} \\
\midrule
\task{GeoWP} &
\rolebn\vs
{\fontspec{kalpurush.ttf}তোমার কাজ হলো নিচে দেওয়া বাংলা জ্যামিতির সমস্যাটি সমাধান করা এবং শেষ উত্তরটি ইংরেজিতে দেওয়া।}\vs
\inpbn{প্রশ্ন:}{problem}\vs
{\fontspec{kalpurush.ttf}শর্ত:}
\bnreqA
\bnreqB
\bnreqEnd\vs
\bnout\ \cotfmt \\[4pt]
\bottomrule
\end{tabular}
\end{table*}

\begin{table*}[!tp]
\centering
\footnotesize
\renewcommand{\arraystretch}{1.25}
\setlength{\tabcolsep}{5pt}
\begin{tabular}{P{0.085\textwidth}P{0.86\textwidth}}
\toprule
\task{MCQ} &
\rolebn\vs
{\fontspec{kalpurush.ttf}তোমার কাজ হলো নিচে দেওয়া বাংলা বহুনির্বাচনী জ্যামিতির প্রশ্নটি সমাধান করে সঠিক অপশনটি বেছে নেওয়া।}\vs
\inpbn{প্রশ্ন:}{problem}\quad {\fontspec{kalpurush.ttf}অপশন:}\quad \inp{A)\{option-A\}}\quad \inp{B)\{option-B\}}\quad \inp{C)\{option-C\}}\quad \inp{D)\{option-D\}}\vs
{\fontspec{kalpurush.ttf}শর্ত:}
\bnreqA
\bnreqB
\bu{{\fontspec{kalpurush.ttf}শেষ উত্তর দেওয়ার আগে কীভাবে সমাধান করেছ, তা সহজভাবে ধাপে ধাপে দেখাবে এবং চূড়ান্ত অপশনটি দেবে।}}\vs
\bnout\ \fmt{Reasoning: \{step-by-step reasoning\}}\quad\fmt{Answer: \{answer option\}} \\[4pt]
\bottomrule
\end{tabular}
\end{table*}

\begin{table*}[!tp]
\centering
\footnotesize
\renewcommand{\arraystretch}{1.25}
\setlength{\tabcolsep}{5pt}
\begin{tabular}{P{0.085\textwidth}P{0.86\textwidth}}
\toprule
\task{SV} &
\rolebn\vs
{\fontspec{kalpurush.ttf}তোমার কাজ হলো নিচে দেওয়া বাংলা জ্যামিতির বক্তব্যটি সত্য নাকি মিথ্যা তা যাচাই করা।}\vs
\inpbn{প্রশ্ন:}{problem}\vs
{\fontspec{kalpurush.ttf}শর্ত:}
\bnreqA
\bu{{\fontspec{kalpurush.ttf}প্রয়োজন অনুযায়ী জ্যামিতির সূত্র, নিয়ম ও উপপাদ্য ব্যবহার করে ধাপে ধাপে চিন্তা করে বক্তব্যটি সঠিক কি না নির্ধারণ করো।}}
\bnreqEnd\vs
\bnout\ \fmt{Reasoning: \{step-by-step reasoning\}}\quad\fmt{Answer: \{answer option\}} \\
\bottomrule
\end{tabular}
\caption{Bangla chain-of-thought (CoT-BN) prompts for the text-only tasks.}
\label{tab:prompt_bn_text}
\end{table*}

\begin{table*}[!tp]
\centering
\footnotesize
\renewcommand{\arraystretch}{1.25}
\setlength{\tabcolsep}{5pt}
\begin{tabular}{P{0.085\textwidth}P{0.86\textwidth}}
\toprule
\rowcolor{zsblue}\textbf{Setting} & \textbf{Prompt} \\
\midrule
\task{Visual} &
\rolebn\vs
{\fontspec{kalpurush.ttf}তোমার কাজ হলো নিচে দেওয়া বাংলা জ্যামিতির সমস্যাটি সমাধান করা এবং শেষ উত্তরটি ইংরেজিতে দেওয়া।}\vs
\inpbn{প্রশ্ন:}{problem}\quad {\fontspec{kalpurush.ttf}যদি প্রশ্নের সঙ্গে কোনো ছবি বা চিত্র দেওয়া থাকে, তাহলে ছবিটি ভালোভাবে দেখে সেখানে থাকা জ্যামিতিক সম্পর্ক ও তথ্য বুঝে সমস্যাটি সমাধান করবে।}\quad \inpbn{চিত্র:}{image}\vs
{\fontspec{kalpurush.ttf}শর্ত:}
\bnreqA
\bnreqB
\bu{{\fontspec{kalpurush.ttf}ছবিতে দেওয়া সব গুরুত্বপূর্ণ তথ্য ভালোভাবে বিশ্লেষণ করবে।}}
\bnreqEnd\vs
\bnout\ \cotfmt \\[4pt]
\bottomrule
\end{tabular}
\end{table*}

\begin{table*}[!tp]
\centering
\footnotesize
\renewcommand{\arraystretch}{1.25}
\setlength{\tabcolsep}{5pt}
\begin{tabular}{P{0.085\textwidth}P{0.86\textwidth}}
\toprule
\task{V+Q} &
\rolebn\vs
{\fontspec{kalpurush.ttf}তোমার কাজ হলো নিচে দেওয়া বাংলা জ্যামিতির সমস্যাটি সমাধান করা এবং শেষ উত্তরটি ইংরেজিতে দেওয়া। প্রশ্নের সঙ্গে ছবি বা চিত্র দেওয়া, ছবিটি ভালোভাবে দেখে সেখানে থাকা জ্যামিতিক সম্পর্ক ও তথ্য বুঝে সমস্যাটি সমাধান করবে।}\vs
\inpbn{প্রশ্ন:}{problem}\quad \inpbn{চিত্র:}{image}\vs
{\fontspec{kalpurush.ttf}শর্ত:}
\bnreqA
\bnreqB
\bu{{\fontspec{kalpurush.ttf}ছবিতে দেওয়া সব গুরুত্বপূর্ণ তথ্য ভালোভাবে বিশ্লেষণ করবে।}}
\bnreqEnd\vs
\bnout\ \cotfmt \\[4pt]
\bottomrule
\end{tabular}
\end{table*}

\begin{table*}[!tp]
\centering
\footnotesize
\renewcommand{\arraystretch}{1.25}
\setlength{\tabcolsep}{5pt}
\begin{tabular}{P{0.085\textwidth}P{0.86\textwidth}}
\toprule
\task{P+Q} &
\rolebn\vs
{\fontspec{kalpurush.ttf}তোমার কাজ হলো নিচে দেওয়া বাংলা জ্যামিতির সমস্যাটি সমাধান করা এবং শেষ উত্তরটি ইংরেজিতে দেওয়া। প্রশ্নের সঙ্গে চিত্রের বর্ণনা দেওয়া , চিত্রের বর্ণনা ভালোভাবে দেখে সেখানে থাকা জ্যামিতিক সম্পর্ক ও তথ্য বুঝে সমস্যাটি সমাধান করবে।}\vs
\inpbn{প্রশ্ন:}{problem}\quad \inpbn{বর্ণনা:}{perception}\vs
{\fontspec{kalpurush.ttf}শর্ত:}
\bnreqA
\bnreqB
\bu{{\fontspec{kalpurush.ttf}চিত্রের বর্ণনাতে দেওয়া সব গুরুত্বপূর্ণ তথ্য ভালোভাবে বিশ্লেষণ করবে।}}
\bnreqEnd\vs
\bnout\ \cotfmt \\[4pt]
\bottomrule
\end{tabular}
\end{table*}

\begin{table*}[!tp]
\centering
\footnotesize
\renewcommand{\arraystretch}{1.25}
\setlength{\tabcolsep}{5pt}
\begin{tabular}{P{0.085\textwidth}P{0.86\textwidth}}
\toprule
\task{V+P+Q} &
\rolebn\vs
{\fontspec{kalpurush.ttf}তোমার কাজ হলো নিচে দেওয়া বাংলা জ্যামিতির সমস্যাটি সমাধান করা এবং শেষ উত্তরটি ইংরেজিতে দেওয়া। প্রশ্নের সঙ্গে ছবি বা চিত্র ও চিত্রের বর্ণনা দেওয়া ,চিত্র ও চিত্রের বর্ণনা ভালোভাবে দেখে সেখানে থাকা জ্যামিতিক সম্পর্ক ও তথ্য বুঝে সমস্যাটি সমাধান করবে।}\vs
\inpbn{প্রশ্ন:}{problem}\quad \inpbn{বর্ণনা:}{perception}\quad \inpbn{চিত্র:}{image}\vs
{\fontspec{kalpurush.ttf}শর্ত:}
\bnreqA
\bnreqB
\bu{{\fontspec{kalpurush.ttf}ছবি ও ছবির বর্ণনাতে দেওয়া সব গুরুত্বপূর্ণ তথ্য ভালোভাবে বিশ্লেষণ করবে।}}
\bnreqEnd\vs
\bnout\ \cotfmt \\
\bottomrule
\end{tabular}
\caption{Bangla chain-of-thought (CoT-BN) prompts for the diagram-based settings.}
\label{tab:prompt_bn_visual}
\end{table*}

\section{Qualitative Examples of Model Responses}
\label{app:responses}

To illustrate how the evaluated models solve BanglaGeo problems, we show one
correctly solved problem for each of the eight models under English CoT
prompting. Responses are copied from the raw model output and shortened with
[\ldots]; for the two reasoning models, the \texttt{<think>} trace is
omitted and only the final reasoning is shown.

\paragraph{VisGeo and GeoWP.}
Table~\ref{tab:qual_examples_a} shows two diagram-based problems solved
under the Vision-Grounded (V+Q) setting and two open-ended word problems.
In both VisGeo examples, the model first reads the relevant angles from the
diagram and then applies a single theorem to reach the answer.

\paragraph{MCQ and SV.}
Table~\ref{tab:qual_examples_b} shows three multiple-choice questions and one
statement-verification item. The MCQ responses compute the value first and
then select the matching option, and the SV response checks the statement
against a basic property of triangles.

\begingroup
\newcommand{\mname}[1]{\mbox{\footnotesize\bfseries #1}}
\newcommand{\lab}[1]{\textbf{#1:}~}
\newcommand{\tr}[1]{ (\textit{#1})}
\newcommand{\rs}[1]{\par\vspace{12pt}\lab{Response}#1}
\newcolumntype{M}[1]{>{\raggedright\arraybackslash}m{#1}}

\begin{table*}[!t]
\centering
\small
\renewcommand{\arraystretch}{1.4}\renewcommand{\baselinestretch}{1.18}\selectfont
\setlength{\tabcolsep}{10pt}\setlength{\aboverulesep}{0pt}\setlength{\belowrulesep}{0pt}
\begin{tabular}{@{}M{0.18\textwidth}!{\vrule}M{0.75\textwidth}@{}}
\toprule
\multicolumn{1}{c!{\vrule}}{\rule{0pt}{16pt}\textbf{Model}} & \multicolumn{1}{c}{\textbf{Problem and Model Response}} \\[6pt]
\midrule

\mname{Gemma-3-12B}\par\vspace{4pt}{\footnotesize VisGeo (V+Q)} &
\vspace{10pt}
\begin{minipage}[c]{0.21\textwidth}\centering
  \includegraphics[width=\linewidth,height=3.2cm,keepaspectratio]{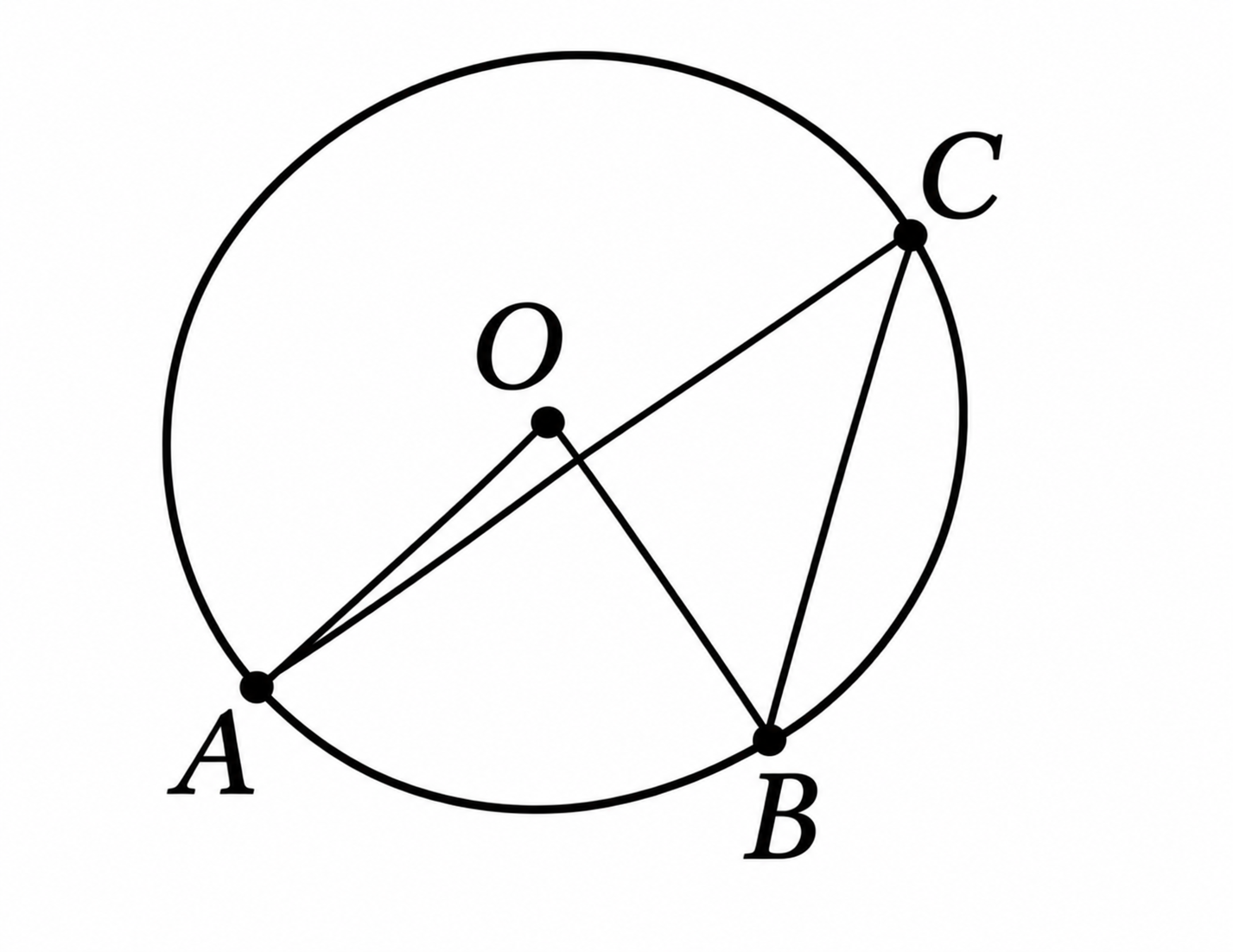}
\end{minipage}\hfill
\begin{minipage}[c]{0.51\textwidth}
\lab{Question}{\fontspec{kalpurush.ttf}চিত্রে, O কেন্দ্রবিশিষ্ট ABC বৃত্তে $\angle AOB = 80^\circ$ হলে, $\angle ACB =$ কত?}
\tr{In the figure, O is the centre of circle ABC. If $\angle AOB = 80^\circ$, what is $\angle ACB$?}
\rs{The angle $\angle AOB$ is the central angle subtended by the arc AB. The angle $\angle ACB$ is the inscribed angle subtended by the same arc AB. The inscribed angle theorem states that the measure of an inscribed angle is half the measure of its corresponding central angle. Therefore, $\angle ACB = (1/2) \cdot \angle AOB = (1/2) \cdot 80^\circ = 40^\circ$. Answer: $40^\circ$}
\end{minipage}
\vspace{10pt} \\
\midrule

\mname{GLM-4.1V-}\newline\mname{9B-Thinking}\par\vspace{4pt}{\footnotesize VisGeo (V+Q)} &
\vspace{10pt}
\begin{minipage}[c]{0.21\textwidth}\centering
  \includegraphics[width=\linewidth,height=3.2cm,keepaspectratio]{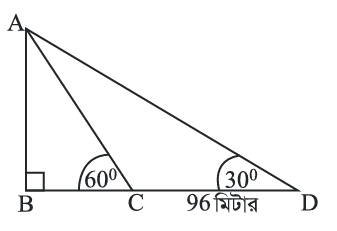}
\end{minipage}\hfill
\begin{minipage}[c]{0.51\textwidth}
\lab{Question}{\fontspec{kalpurush.ttf}চিত্রে, CD = 96 মিটার। $\angle CAD$ এর ডিগ্রি পরিমাপ নির্ণয় করো।}
\tr{In the figure, CD = 96 m. Find the measure of $\angle CAD$ in degrees.}
\rs{ From the diagram, I can observe: (1) Point B appears to have a right angle ($90^\circ$); (2) at point C, there's a $60^\circ$ angle ($\angle ACB = 60^\circ$); (3) at point D, there's a $30^\circ$ angle ($\angle CDA = 30^\circ$). [\ldots] Point C lies on line BD, so $\angle ACD = 180^\circ - 60^\circ = 120^\circ$. [\ldots] $\angle CAD = 180^\circ - 150^\circ = 30^\circ$. Answer: $30^\circ$}
\end{minipage}
\vspace{10pt} \\
\midrule

\mname{MiniCPM-V-4.5}\par\vspace{4pt}{\footnotesize GeoWP} &
\vspace{10pt}
\lab{Question}{\fontspec{kalpurush.ttf}$\Delta PQR$ ও $\Delta XYZ$ এর অনুরূপ বাহুগুলো সমানুপাতিক, $\angle Q = 60^\circ$ এবং $\angle R = 40^\circ$ হলে, $\angle X =$ কত?}
\tr{The corresponding sides of $\Delta PQR$ and $\Delta XYZ$ are proportional. If $\angle Q = 60^\circ$ and $\angle R = 40^\circ$, find $\angle X$.}
\rs{Given that $\Delta PQR$ and $\Delta XYZ$ are similar triangles ({\fontspec{kalpurush.ttf}অনুরূপ বাহুগুলো সমানুপাতিক}), their corresponding angles are equal. [\ldots] $\angle P = 180^\circ - 60^\circ - 40^\circ = 80^\circ$. Since the triangles are similar, $\angle X$ corresponds to $\angle P$. [\ldots] So, $\angle X = 80^\circ$. Answer: $80^\circ$}
\vspace{10pt} \\
\midrule

\mname{Phi-4-Reasoning-}\newline\mname{Vision-15B}\par\vspace{4pt}{\footnotesize GeoWP} &
\vspace{10pt}
\lab{Question}{\fontspec{kalpurush.ttf}$\triangle ABC$-এর BC বাহুর সমান্তরাল রেখাংশ PQ, AB ও AC-কে P ও Q বিন্দুতে ছেদ করে। AB : AP = 15 : 14 এবং AC = 60 মিটার হলে, CQ-এর মান নির্ণয় কর।}
\tr{A segment PQ parallel to side BC of $\triangle ABC$ cuts AB and AC at P and Q. If AB\,:\,AP = 15\,:\,14 and AC = 60 m, find CQ.}
\rs{Since PQ is parallel to BC, triangles APQ and ABC are similar. The ratio $AP/AB = 14/15$ implies $AQ/AC = 14/15$. Given AC = 60 m, $AQ = (14/15) \times 60 = 56$ m. Thus, $CQ = AC - AQ = 60 - 56 = 4$ m. Answer: 4 meters.}
\vspace{10pt} \\
\bottomrule
\end{tabular}
\renewcommand{\baselinestretch}{1}\normalsize
\caption{Correctly solved examples (VisGeo and GeoWP) under English CoT
prompting; VisGeo problems use the Vision-Grounded (V+Q) setting. Responses
are copied from the raw model output and abridged with [\ldots]; for reasoning
models the \texttt{<think>} trace is omitted. English translations are given in brackets.}
\label{tab:qual_examples_a}
\end{table*}

\begin{table*}[!t]
\centering
\small
\renewcommand{\arraystretch}{1.4}\renewcommand{\baselinestretch}{1.18}\selectfont
\setlength{\tabcolsep}{10pt}\setlength{\aboverulesep}{0pt}\setlength{\belowrulesep}{0pt}
\begin{tabular}{@{}M{0.18\textwidth}!{\vrule}M{0.75\textwidth}@{}}
\toprule
\multicolumn{1}{c!{\vrule}}{\rule{0pt}{16pt}\textbf{Model}} & \multicolumn{1}{c}{\textbf{Problem and Model Response}} \\[6pt]
\midrule

\mname{Llama-3.2-11B-}\newline\mname{Vision}\par\vspace{4pt}{\footnotesize MCQ} &
\vspace{10pt}
\lab{Question}{\fontspec{kalpurush.ttf}B(12,2) এবং C(14,t) বিন্দুদ্বয়ের সংযোগকারী সরলরেখার ঢাল 3 হলে t-এর মান কত?}
\tr{The slope of the line joining B(12,2) and C(14,t) is 3. What is the value of t?}\par\vspace{4pt}(A)~6 \enspace (B)~7 \enspace (C)~8 \enspace (D)~9
\rs{{\fontspec{kalpurush.ttf}ঢাল} (m) $= (y_2 - y_1)/(x_2 - x_1)$ [\ldots] $3 = (t - 2)/(14 - 12)$, \; $3 = (t - 2)/2$ [\ldots] $6 = t - 2$, \; $8 = t$. {\fontspec{kalpurush.ttf}সুতরাং, t এর মান হল 8।} Answer: C) 8 \;\textit{(reasoning written in Bangla despite the English CoT instruction)}}
\vspace{10pt} \\
\midrule

\mname{Pixtral-12B}\par\vspace{4pt}{\footnotesize MCQ} &
\vspace{10pt}
\lab{Question}{\fontspec{kalpurush.ttf}$2x - y = 4$ একটি সরলরেখার সমীকরণ। P(t,$-$4) বিন্দুটি রেখাটির উপর অবস্থিত হলে t-এর মান কত?}
\tr{$2x - y = 4$ is the equation of a line. If the point P(t, $-4$) lies on it, what is the value of t?}\par\vspace{4pt}(A)~12 \enspace (B)~6 \enspace (C)~4 \enspace (D)~0
\rs{The given equation of the line is $2x - y = 4$. The point $P(t, -4)$ lies on this line. To find the value of $t$, we substitute $y = -4$ into the equation of the line: $2x - (-4) = 4$, \; $2x + 4 = 4$, \; $2x = 0$, \; $x = 0$. Therefore, the value of $t$ is $0$. Answer: D) 0}
\vspace{10pt} \\
\midrule

\mname{Qwen2.5-VL-32B}\par\vspace{4pt}{\footnotesize MCQ} &
\vspace{10pt}
\lab{Question}{\fontspec{kalpurush.ttf}$\sin(90^\circ - 3\theta) = 1/\sqrt{2}$ হলে $\theta =$ কত?}
\tr{If $\sin(90^\circ - 3\theta) = 1/\sqrt{2}$, what is $\theta$?}\par\vspace{4pt}(A)~$15^\circ$ \enspace (B)~$30^\circ$ \enspace (C)~$45^\circ$ \enspace (D)~$60^\circ$
\rs{Step 1 (Cofunction Identity): $\sin(90^\circ - 3\theta) = \cos(3\theta)$, so $\cos(3\theta) = 1/\sqrt{2}$. Step 2: $\cos(45^\circ) = 1/\sqrt{2}$, therefore $3\theta = 45^\circ$. Step 3: $\theta = 45^\circ/3 = 15^\circ$. Step 4 (Verify): $\sin(90^\circ - 45^\circ) = \sin(45^\circ) = 1/\sqrt{2}$. [\ldots] Answer: A) $15^\circ$}
\vspace{10pt} \\
\midrule

\mname{InternVL3-8B}\par\vspace{4pt}{\footnotesize SV} &
\vspace{10pt}
\lab{Statement}{\fontspec{kalpurush.ttf}একটি ত্রিভুজের দুটি কোণের যোগফল $90^\circ$ হলে তৃতীয় কোণটি স্থূলকোণ।}
\tr{If the sum of two angles of a triangle is $90^\circ$, the third angle is obtuse.}
\rs{In a triangle, the sum of the interior angles is always $180^\circ$. If the sum of two angles is $90^\circ$, then the third angle must be $180^\circ - 90^\circ = 90^\circ$. An angle of $90^\circ$ is a right angle, not a obtuse angle. Therefore, the statement is False. Answer: False}
\vspace{10pt} \\
\bottomrule
\end{tabular}
\renewcommand{\baselinestretch}{1}\normalsize
\caption{Correctly solved examples (MCQ and SV) under English CoT prompting.
Responses are copied from the raw model output and abridged with [\ldots]. English translations are given in brackets.}
\label{tab:qual_examples_b}
\end{table*}
\endgroup

\section{Human Evaluation}
\label{app:human}

\subsection{Scoring Rubric}
\label{app:human_rubric}

For human evaluation, each response is scored from 0 to 2 on four independent dimensions: visual
perception, knowledge, reasoning, and language (Table~\ref{tab:rubric}).
A score of 2 means no error, 1 a partial error, and 0 a severe error, so a
response can receive at most 8 points. Scoring the dimensions separately
lets us tell whether a wrong answer comes from misreading the diagram,
recalling the wrong theorem, making an invalid step, or misunderstanding the
Bangla text.

\begin{table*}[!tp]
\centering
\footnotesize
\setlength{\tabcolsep}{5pt}%
\renewcommand{\arraystretch}{1.25}%
\newcolumntype{L}[1]{>{\raggedright\arraybackslash}p{#1}}%
\begin{tabular}{L{0.13\textwidth} L{0.19\textwidth} L{0.18\textwidth} L{0.19\textwidth} L{0.18\textwidth}}
\toprule
\rowcolor{gray!12}
\textbf{Dimension} & \textbf{What It Assesses} & \textbf{2 -- No Error} & \textbf{1 -- Partial Error} & \textbf{0 -- Severe Error} \\
\midrule
\textbf{Visual Perception} &
Reading the figure, labels, given values, and spatial configuration. &
All givens are read exactly as stated or drawn. &
Some givens are misread, but the overall configuration is correct. &
The solution is built on a wrong figure or wrong givens. \\
\addlinespace[2pt]
\textbf{Knowledge} &
Recalling and applying theorems, definitions, and formulas. &
Every theorem and formula used is correct and appropriate. &
The right concept is used, but imprecisely or with a wrong substitution. &
A nonexistent or fundamentally wrong theorem or formula is used. \\
\addlinespace[2pt]
\textbf{Reasoning} &
Validity of the derivation, computation, and case analysis. &
Every step is valid; computations and case checks are correct. &
The strategy is sound, but has a logical gap or calculation slip. &
Steps do not connect, or the conclusion does not follow. \\
\addlinespace[2pt]
\textbf{Language} &
Understanding the Bangla problem text and technical terms. &
All Bangla terms and clauses are understood correctly. &
Some terms are misread, but the problem is mostly understood. &
The Bangla is not understood; a different problem is solved. \\
\bottomrule
\end{tabular}
\caption{Error-analysis rubric for human evaluation. Each model response is
scored 0--2 on each of the four dimensions independently, giving a maximum of
8 points per response.}
\label{tab:rubric}
\end{table*}

\subsection{Annotated Example}
\label{app:human_example}

Besides the scores, annotators highlighted the text spans responsible for
each lost point and could add a short comment.
Figure~\ref{fig:human_example} shows one annotated response, in which a
single answer contains errors in all four dimensions.

\begingroup
\definecolor{hlV}{HTML}{DBEAFE}\definecolor{ulV}{HTML}{2563EB}
\definecolor{hlK}{HTML}{FEF3C7}\definecolor{ulK}{HTML}{D97706}
\definecolor{hlR}{HTML}{FCE7F3}\definecolor{ulR}{HTML}{DB2777}
\definecolor{hlL}{HTML}{D1FAE5}\definecolor{ulL}{HTML}{059669}
\setlength{\fboxsep}{1.2pt}
\newcommand{\hV}[1]{\colorbox{hlV}{\strut #1}}
\newcommand{\hK}[1]{\colorbox{hlK}{\strut #1}}
\newcommand{\hR}[1]{\colorbox{hlR}{\strut #1}}
\newcommand{\hL}[1]{\colorbox{hlL}{\strut #1}}
\newcommand{\dimtag}[2]{\textcolor{#1}{\textbf{#2}}}

\begin{figure*}[!tp]
\begin{tcolorbox}[colback=white, colframe=black!35, boxrule=0.5pt, arc=2pt,
  left=8pt, right=8pt, top=6pt, bottom=6pt]
\small
\begin{minipage}[t]{0.27\textwidth}
\vspace{0pt}\centering
\includegraphics[width=0.95\linewidth]{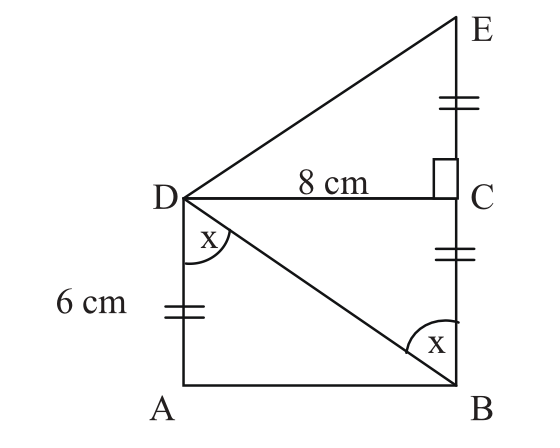}
\end{minipage}\hfill
\begin{minipage}[t]{0.70\textwidth}
\vspace{0pt}
\textbf{Problem:}\\
{\fontspec{kalpurush.ttf}চিত্রে $AD = BC = CE = 6$ সে.মি., $DC = 8$ সে.মি. এবং $\angle DCE = 90^\circ$ হলে চতুর্ভুজ $ABED$ এর পরিসীমা কত সে.মি.?}\par\vspace{2pt}
{\footnotesize\itshape\color{black!65} In the figure, $AD = BC = CE = 6$~cm, $DC = 8$~cm and $\angle DCE = 90^\circ$. What is the perimeter of quadrilateral $ABED$ in cm?}\par\vspace{4pt}
\textbf{Model:} Llama-3.2-11B-Vision\par\textbf{Ground Truth:} 36 \quad \textbf{Model Answer:} 26.72\par\vspace{4pt}
\textbf{Scores (0--2):}
\dimtag{ulV}{Visual}~1 \enspace \dimtag{ulK}{Knowledge}~1 \enspace
\dimtag{ulR}{Reasoning}~1 \enspace \dimtag{ulL}{Language}~1 \enspace
(Total 4/8)\par\vspace{4pt}
\textbf{Legend:} \hV{Visual Perception} \hK{Knowledge} \hR{Reasoning} \hL{Language}
\end{minipage}

\vspace{6pt}\hrule\vspace{6pt}
\textbf{Model response (highlighted by the annotator):}\par\vspace{3pt}
\footnotesize\raggedright
\textbf{Step 1: Analyze the image and identify the given information.}
The image shows a geometric figure with various points (A, B, C, D, E) and line
segments (AB, BC, CD, DE). \hV{The lengths of some segments are given: AB = 6 cm},
DC = 8 cm. There are also angles marked at points D and B, denoted as x.\par\vspace{3pt}
\textbf{Step 2: Identify the type of triangle and its properties.}
The figure appears to be a right-angled triangle with the right angle at point D.
Since DC is given as 8 cm and \hV{AB is 6 cm}, we can use the Pythagorean theorem to
find the length of the third side, which is the hypotenuse DE.\par\vspace{3pt}
\textbf{Step 3: Apply the Pythagorean theorem.}
$DE^2 = AB^2 + BC^2$, \; $DE^2 = 6^2 + 8^2 = 100$, \; $DE = 10$.\par\vspace{3pt}
\textbf{Step 4: Find the length of the remaining side.}
\hR{Since the triangle is right-angled at D, we use the Pythagorean theorem again:}
\hK{$AD^2 = DE^2 + CD^2$}, \; $AD^2 = 10^2 + 8^2 = 164$, \; $AD \approx 12.72$.\par\vspace{3pt}
\textbf{Step 5: Calculate the perimeter of the triangle.}
\hK{To find the perimeter of the triangle, we add the lengths of all three sides:}\\
\hK{Perimeter = AB + BC + CD = 6 + 8 + 12.72 = 26.72}\par\vspace{3pt}
\textbf{Answer:} \hL{The perimeter of the triangle is approximately 26.72 cm.}\par\vspace{6pt}
\small
\textbf{Annotator comment:} \textit{``$AD^2 = DE^2 + CD^2$'' is a wrong formula, so it is both a reasoning and a knowledge error.}
\end{tcolorbox}
\caption{Example of a human-annotated VisGeo response, with error spans
highlighted by dimension following the rubric (Table~\ref{tab:rubric}).
The model reads the 6~cm side as $AB$ instead of $AD$ (visual perception),
derives $AD$ from a right angle at $D$ that does not exist (reasoning) and a wrong formula
(knowledge), and treats the quadrilateral \textit{ABED} as a triangle
(language). The correct perimeter is $AB + BE + ED + DA = 8 + 12 + 10 + 6 = 36$~cm.}
\label{fig:human_example}
\end{figure*}
\endgroup

\subsection{Inter-Annotator Agreement}
\label{app:human_agreement}

\begin{figure}[htbp]
\centering
\includegraphics[width=\columnwidth]{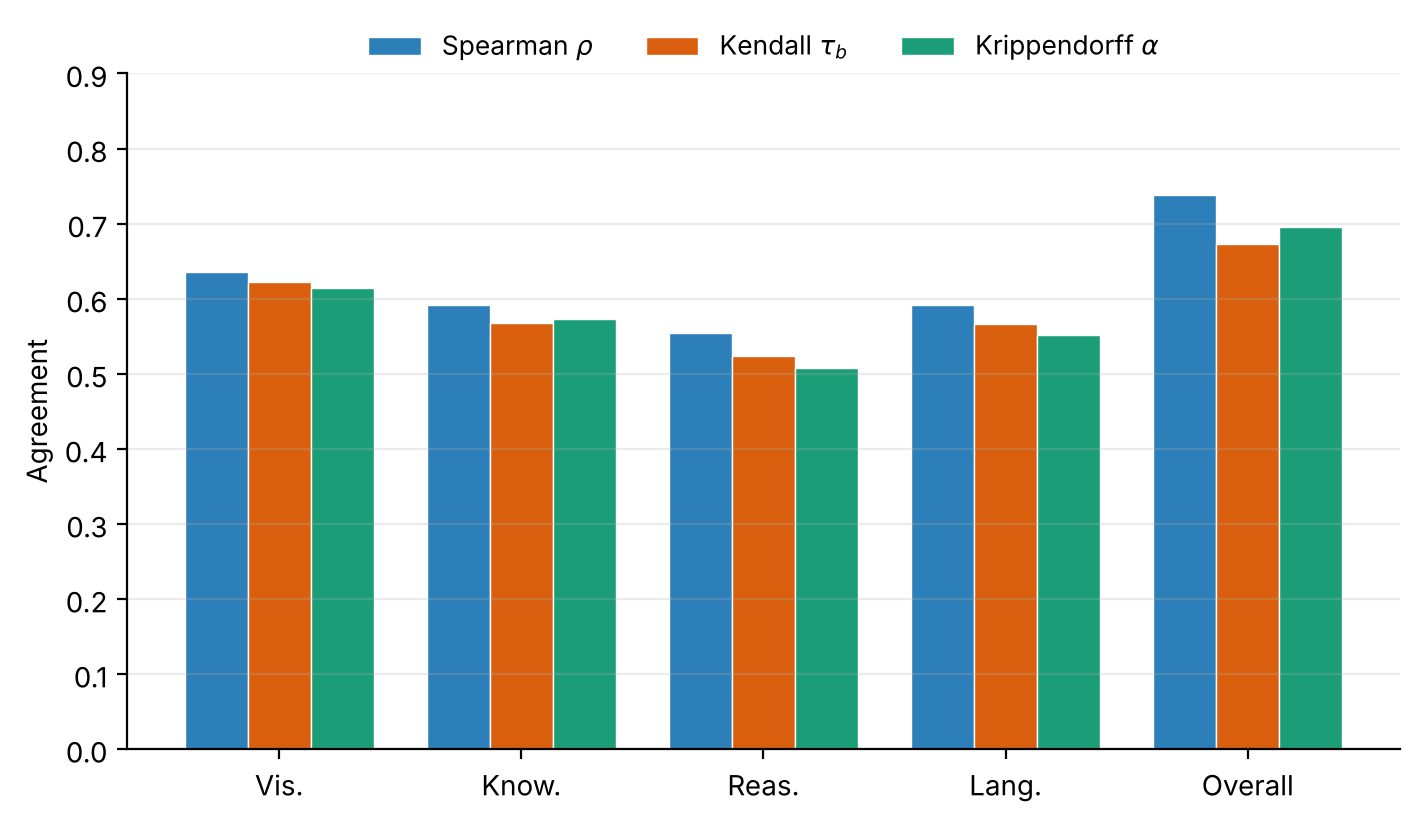}
\caption{Inter-annotator agreement by dimension under three measures (Spearman
$\rho$, Kendall $\tau_b$, Krippendorff $\alpha$), aggregated over the six groups.
Agreement is highest on the aggregate score and lowest on reasoning.}
\label{fig:agreement_metrics}
\end{figure}

We quantify inter-annotator agreement with three complementary measures:
Spearman's~$\rho$ and Kendall's~$\tau_b$ (averaged over within-group annotator
pairs and then over the six groups), and Krippendorff's ordinal~$\alpha$
(computed per group and averaged). Table~\ref{tab:agreement_all} and
Figure~\ref{fig:agreement_metrics} summarise the results; the Spearman column
reproduces Table~\ref{tab:spearman_summary}. All three measures agree that
annotators are most consistent on the aggregate $0$--$8$ score and least
consistent on reasoning, confirming that disagreement concentrates on where a
multi-step solution goes wrong rather than on its overall quality.

\begin{table}[htbp]
\centering
\footnotesize
\setlength{\tabcolsep}{4pt}
\begin{tabular}{l ccc}
\toprule
\textbf{Dimension} & \textbf{Spearman $\rho$} & \textbf{Kendall $\tau_b$} & \textbf{Kripp.\ $\alpha$} \\
\midrule
Visual Perception & 0.64 & 0.62 & 0.61 \\
Knowledge         & 0.59 & 0.57 & 0.57 \\
Reasoning         & 0.55 & 0.52 & 0.51 \\
Language          & 0.59 & 0.57 & 0.55 \\
\midrule
Overall ($0$--$8$) & \textbf{0.74} & \textbf{0.67} & \textbf{0.70} \\
\bottomrule
\end{tabular}
\caption{Inter-annotator agreement by dimension. Overall is the $0$--$8$ total score; the Spearman column reproduces Table~\ref{tab:spearman_summary}, shown here together with Kendall's $\tau_b$ and Krippendorff's $\alpha$. Computed on the eight evaluated models}
\label{tab:agreement_all}
\end{table}

\subsection{Per-Model Scores}
\label{app:human_ranking}

Table~\ref{tab:human_ranking} lists each model's mean human score per dimension
and overall ($\Sigma$/8), i.e.\ the per-model values behind
Figure~\ref{fig:human_radar}. The consensus score per response is the median of
its raters, averaged over responses. The resulting ranking matches VisGeo
accuracy closely (Spearman $\rho \approx 0.86$ between the mean human score and
the mean VisGeo accuracy).

\definecolor{tierGood}{RGB}{35,139,69}   
\definecolor{tierMed}{RGB}{253,174,60}   
\definecolor{tierBad}{RGB}{222,45,38}    

\begin{table}[htbp]
\centering
\footnotesize
\setlength{\tabcolsep}{3.5pt}
\renewcommand{\arraystretch}{1.25}
\begin{tabular}{clccccc}
\toprule
\rowcolor{gray!18}
\# & \textbf{Model} & \textbf{Vis.} & \textbf{Know.} & \textbf{Reas.} & \textbf{Lang.} & $\boldsymbol{\Sigma}$\textbf{/8} \\
\midrule
1 & Gemma-3-12B      & 1.68 & 1.71 & 1.44 & \textbf{1.91} & \cellcolor{tierGood!60}\textbf{6.74} \\
2 & MiniCPM-V-4.5    & \textbf{1.69} & 1.67 & 1.56 & 1.81 & \cellcolor{tierGood!50}6.72 \\
3 & Phi-4-RV-15B     & 1.44 & \textbf{1.78} & \textbf{1.67} & 1.83 & \cellcolor{tierGood!50}6.72 \\
4 & GLM-4.1V-9B      & 1.67 & 1.72 & 1.44 & 1.86 & \cellcolor{tierGood!40}6.69 \\
5 & Qwen2.5-VL-32B   & 1.66 & 1.72 & 1.56 & 1.72 & \cellcolor{tierGood!32}6.66 \\
6 & InternVL3-8B     & 1.50 & 1.42 & 0.92 & 1.81 & \cellcolor{tierMed!58}5.64 \\
7 & Pixtral-12B      & 1.50 & 1.38 & 0.82 & 1.47 & \cellcolor{tierMed!38}5.18 \\
8 & Llama-3.2-11B-V  & 1.41 & 1.06 & 0.82 & 1.41 & \cellcolor{tierBad!42}4.71 \\
\bottomrule
\end{tabular}
\caption{Per-model mean human score by dimension and overall ($\Sigma$/8),
ranked by the overall score. The Overall cell is coloured by tier---strong
(green), medium (amber), weak (red)---with a denser shade for a higher score.
The best value in each column is in \textbf{bold}.}
\label{tab:human_ranking}
\end{table}

\paragraph{Radar normalisation.}
Each dimension in Table~\ref{tab:human_ranking} is scored on $[0,2]$, so before
plotting Figure~\ref{fig:human_radar} we rescale every mean to $[0,1]$ by
dividing by the maximum score:
\[
\tilde{s} \;=\; \frac{s}{2}, \qquad s \in [0,2],
\]
so $2\!\to\!1$, $1\!\to\!0.5$, $0\!\to\!0$; the overall value uses $\Sigma/8$.

\section{Computational Resources}
\label{app:resources}

All experiments were conducted on a single NVIDIA RTX~4090 GPU (24\,GB).

\FloatBarrier

\end{document}